\documentclass{article} %
\let\originalcontentsline\addcontentsline
\usepackage[preprint]{colm2026_conference}
\let\addcontentsline\originalcontentsline

\usepackage{microtype}
\makeatletter\let\hyper@nopatch@caption\@empty\makeatother
\usepackage{hyperref}
\usepackage{url}
\usepackage{booktabs}
\usepackage{amssymb,array}
\usepackage{amsmath}
\usepackage{graphicx}
\usepackage{capt-of,float,needspace}
\usepackage{fvextra}
\DeclareFontFamily{OMS}{zi4}{}
\DeclareFontShape{OMS}{zi4}{m}{n}{<->ssub * cmsy/m/n}{}
\usepackage{tcolorbox}
\tcbuselibrary{breakable,skins}
\definecolor{qaQwen}{HTML}{D8D1EC}
\definecolor{qaInkling}{HTML}{DFDFE2}
\definecolor{qaClaude}{HTML}{E6B29F}
\definecolor{qaGPT}{HTML}{AEBAC7}
\definecolor{qaTrained}{HTML}{91C0B9}
\definecolor{qaAccent}{HTML}{175E59}
\definecolor{qaTarget}{HTML}{E5E8EB}
\definecolor{qaInk}{HTML}{253240}
\definecolor{qaTrack}{HTML}{EDF0F2}

\tcbset{qaAccent/.style={coltitle=white}}
\newtcolorbox{forecastbox}[2]{
  enhanced,breakable,sharp corners,boxrule=.55pt,boxsep=0pt,
  left=8pt,right=8pt,top=6pt,bottom=6pt,middle=5pt,
  toptitle=4pt,bottomtitle=4pt,before skip=9pt,after skip=8pt,
  colframe=qa#1!78!qaInk,colback=white,colbacktitle=qa#1,
  coltitle=qaInk,qa#1/.try,
  title={#2},title after break={#2},fonttitle=\small\bfseries,
  before upper={\setlength{\parskip}{3pt}\setlength{\parindent}{0pt}},
  segmentation style={solid,draw=qa#1!78!qaInk,line width=.45pt},
  fontlower=\footnotesize,coltext=qaInk,
  before lower={\colorlet{qaBar}{qa#1!78!qaInk}\setlength{\parskip}{0pt}},
}
\newenvironment{readerquestion}[2]{%
  \noindent\begin{minipage}{\linewidth}%
  \raggedright\footnotesize
  \ifnum#1=1\textbf{Downstream effect questions}\hfill
    \textbf{Reader probability}\par\vspace{4pt}\fi
  \textbf{#1.} #2\par\vspace{2pt}%
}{\end{minipage}\par\vspace{6pt}}
\newcommand{\readeroption}[4]{%
  \noindent\makebox[.035\linewidth][l]{\ifnum#1=1$\checkmark$\fi}%
  \parbox[t]{.625\linewidth}{\raggedright\ifnum#1=1\bfseries\fi #2}%
  \hfill\makebox[.22\linewidth][l]{%
    \rlap{\color{qaTrack}\rule{.22\linewidth}{5pt}}%
    \color{qaBar}\rule{#3\dimexpr.22\linewidth\relax}{5pt}}%
  \makebox[.10\linewidth][r]{\ifnum#1=1\bfseries\fi #4\%}\par\vspace{1pt}}

\definecolor{darkblue}{rgb}{0,0,0.5}
\hypersetup{
    pdftitle={Decision Assistants},
    pdfauthor={Shashwat Goel, Shashwat Chandra, Advay Pal, Albert Catalan-Tatjer, Nikhil Chandak, Jonas Geiping},
    colorlinks=true,
    citecolor=darkblue,
    linkcolor=darkblue,
    urlcolor=darkblue,
}

\newcommand{\supplementlink}[1]{\href{https://github.com/shash42/decision-assistants/blob/main/supplement.pdf}{#1}}

\title{Decision Assistants}

\author{%
    Shashwat Goel\textsuperscript{1,2,*}, Shashwat Chandra\textsuperscript{3,*}, Advay Pal\textsuperscript{4,*}\\
    \bfseries Albert Catalan-Tatjer\textsuperscript{1,2,5}, Nikhil Chandak\textsuperscript{2,5}, Jonas Geiping\textsuperscript{1,2,5}\\[6pt]
    {\small\normalfont \textsuperscript{1}ELLIS Institute Tübingen\quad
        \textsuperscript{2}Max Planck Institute for Intelligent Systems}\\
    \textsuperscript{3}Carnegie Mellon University\quad
    {\small\normalfont \textsuperscript{4}CHOAM Technologies, Inc.\quad
        \textsuperscript{5}Tübingen AI Center}%
}

\usepackage{placeins}
\begin{document}
\addtocontents{toc}{\protect\setcounter{tocdepth}{-1}}

\maketitle
\vspace{-1.65em}
{\centering\small
\makebox[\dimexpr\linewidth-2\leftmargini\relax]{%
\href{https://github.com/shash42/decision-assistants}{\raisebox{-.25em}{\includegraphics[height=1.15em]{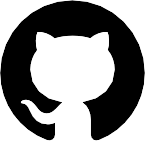}}\,Code}\hfill
\href{https://decision-assistants.com}{\raisebox{-.25em}{\includegraphics[height=1.15em]{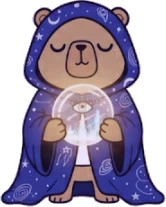}}\,decision-assistants.com}\hfill
\href{https://huggingface.co/datasets/shash42/decision-assistants}{\raisebox{-.25em}{\includegraphics[height=1.15em]{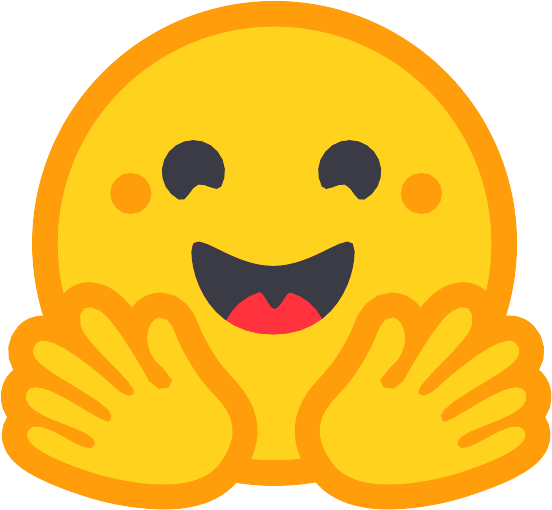}}\,Datasets}\hfill
\href{https://huggingface.co/collections/shash42/decision-assistants-6b2a7bcd95765e1664717014}{\raisebox{-.25em}{\includegraphics[height=1.15em]{figures/links/huggingface.png}}\,Weights}}\par}
\vspace{.65em}
{\renewcommand{\thefootnote}{\fnsymbol{footnote}}\footnotetext[1]{Equal contribution, order randomized.}}

\begin{abstract}
    As execution gets faster with AI agents, we are increasingly bottlenecked by our ability to decide what to do. \textit{Superintelligence} should help us make better decisions. We take a step towards this vision by training language models to predict the consequences of any action in free-form natural language. Users can then decide which action to take based on their preferences. We curate personal, public, and scientific decision instances from the web, as for decisions taken in the real-world, we can eventually know their outcomes. We ask models open-ended questions about the consequences of actions, which makes the predictions long-form, and not formally verifiable. We solve this challenge by measuring \textit{reader outcomes}: a reader model uses the long-form prediction to answer relevant verifiable forecasting questions. This grounds the evaluation in real-world outcomes, creating a scalable supervision signal. Using Reader Outcome Rewards (ROR), we post-train models up to 594B parameters, leading to large improvements in their ability to predict consequences, beating Claude Opus 5.5 and Gemini 4 Neon at $\sim50\times$ lower cost. The trained model's outputs better anticipate important consequences, and faithfully express verbalized uncertainty, becoming both, more informative for readers, and shorter. We hope our work helps build language models that improve human decision making.
\end{abstract}

\setlength{\textfloatsep}{11pt plus 2pt minus 2pt}
\setlength{\floatsep}{10pt plus 2pt minus 2pt}
\setlength{\intextsep}{9pt plus 2pt minus 2pt}
\setlength{\abovecaptionskip}{5pt}
\section{Introduction}

\suppressfloats[t]
\begin{figure}[t]
    \centering
    \raisebox{-0.5\height}{\includegraphics[width=.48\linewidth]{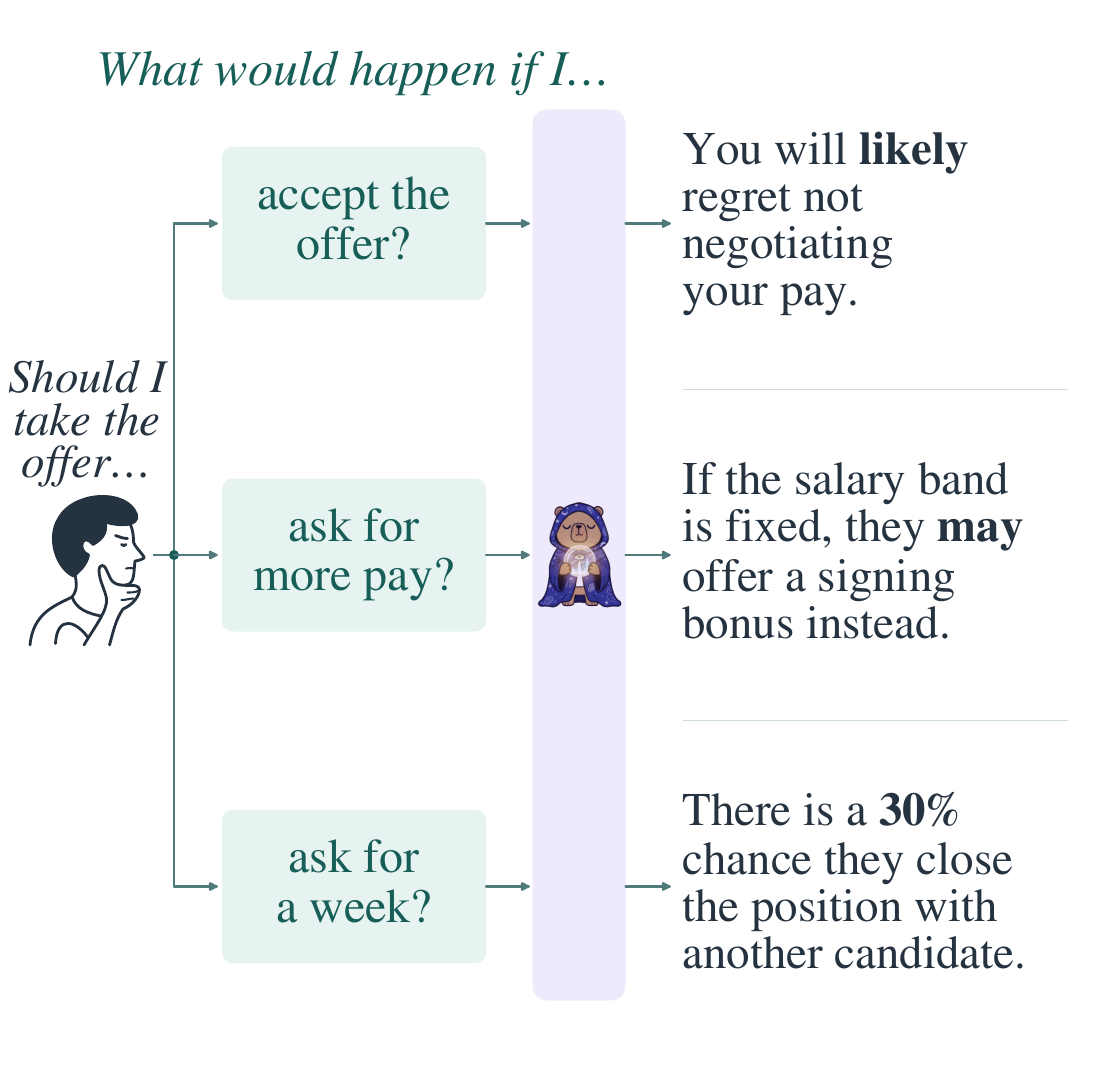}}\hfill
    \raisebox{-0.5\height}{\includegraphics[width=.51\linewidth]{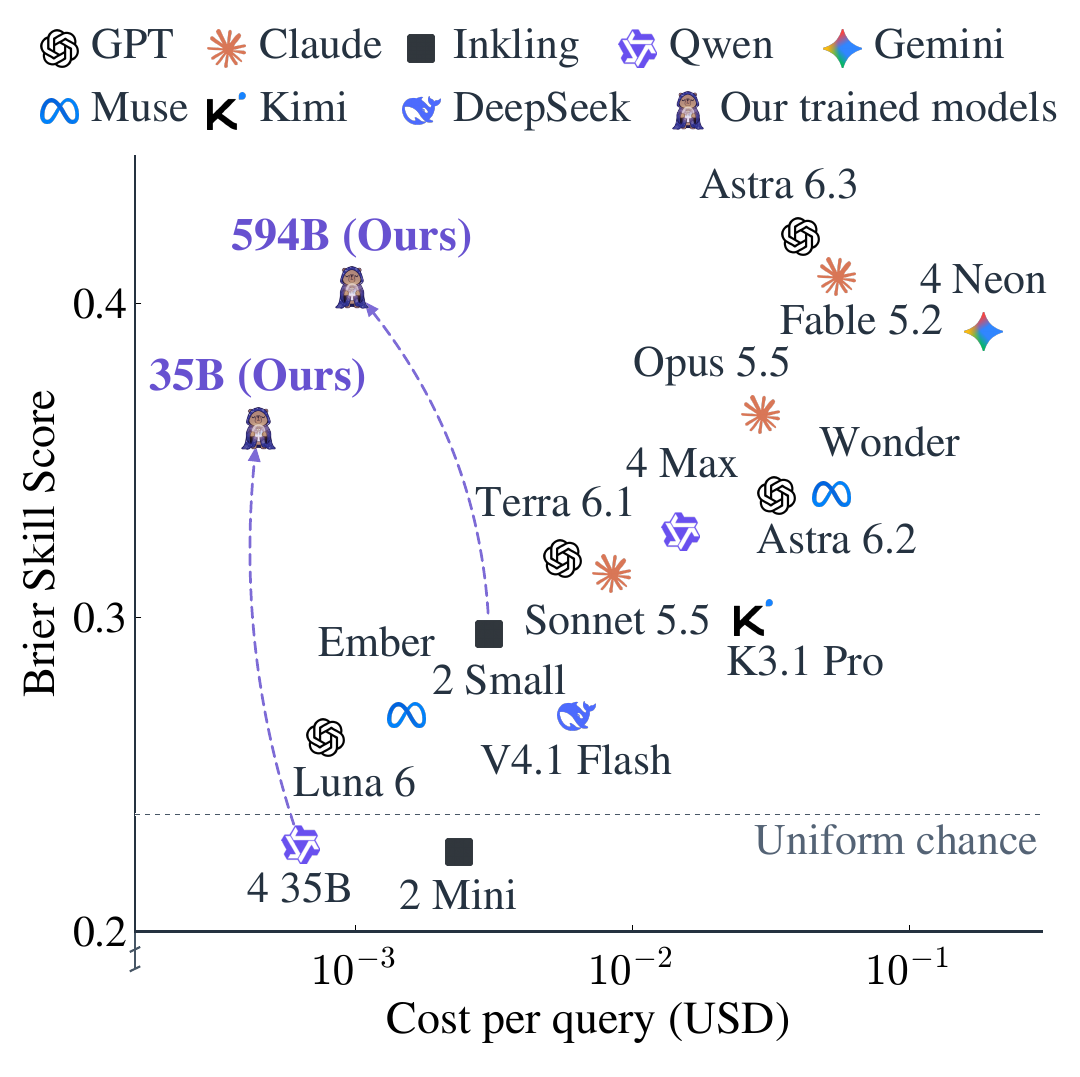}}
    \caption{\looseness -1 \textbf{Our trained models match frontier models at {\boldmath$50\times$} lower cost.} (Left) We study predicting consequences as a core capability for AI decision assistance. (Right) Using our trained models free-form consequence predictions, we find reader models can much better predict verifiable questions about downstream effects. Results are averaged across personal, public, and scientific predictions, at high reasoning effort for all models.}
    \label{fig:overview}
\end{figure}

\textit{``What will happen if I do this?''} We often find ourselves wondering about the effects of our actions~\citep{baumeister2020everyday}. Before making important decisions, we reason through many different scenarios, and yet, it is challenging to anticipate consequences. Language models today can solve the grandest challenges of Mathematics~\citep{alpoge2026riemann, openai2026navierstokes}, demonstrating narrow superintelligence. Yet, while agents can now execute what we tell them to do, they are not as helpful to us in deciding what to do~\citep{openai2026researchacceleration}. This is perhaps because the widely successful paradigm of training with end-to-end outcome rewards is not always feasible for real-world decisions, which are often expensive, irreversible, and take a long time to obtain outcome-based verification. Decision assistance may then require separately training models to anticipate consequences. While an emerging line of research shows language models can now match the best human forecasters on verifiable prediction market forecasting questions~\citep{fri2026parity, metaculus2026summer}, such predictions have limited impact on people's own decisions~\citep{ipsos2026prediction}. So in this work, we ask: \textit{how can we train language models to better assist us with any decision?}

A key conceptual challenge is that it is not only hard, but perhaps also undesirable, to train a single model that tells us what we \textit{should} do, given the importance of our subjective preferences and free will. As illustrated in Figure~\ref{fig:overview}, we instead focus on training models that help us reason through \textit{what would happen} if we took a certain action, with appropriate expressions of uncertainty. Users can then choose the action whose predicted distribution of outcomes they prefer. Crucially, we can eventually know the ground-truth effects of an action that was taken, enabling objective grading. We allow actions and effects to be expressed in natural language for generality across diverse real-world situations.

\looseness -1 From the web, we curate diverse instances where an action was taken under uncertainty, and subsequent events that are plausibly its effects, across personal, public, and scientific decision making. We cannot know how causal the action was to these effects, nor do we know its counterfactuals. The hope is that we can learn from training on such past ``experiences'' to predict the consequences of actions in novel situations, much like a world model~\citep{ha2018worldmodels}. To test this, we evaluate on samples about decisions taken after the training knowledge cutoff, with consequences already known to us. We provide the model context about the situation, and ask it an open-ended question about the effects of the taken action, along a particular dimension.

Consider the question ``If Germany ends the agreement governing the Russian House in Berlin, what will happen to the Goethe Institute in Russia?'' A good prediction should cover multiple important aspects needed for planning, and make non-trivial claims that are as likely to be correct as the confidence expressed in them. This makes predictions long-form and non-trivial to verify, even though we do eventually know the ground-truth outcomes. We evaluate long-form predictions with \textit{reader outcomes}---we ask a reader model what the long-form prediction implies about verifiable downstream prediction questions. A higher Brier skill score on multiple-choice questions about important effects of the action implies the long-form predictions are more informative, as they lead to better calibrated beliefs~\citep{band2024linguistic}. We thus move beyond human preference evaluations of long-form outputs, instead grounding them in verifiable real-world outcomes.

We train models with Reinforcement Learning using Reader Outcome Rewards (ROR), augmented with a subsequent turn from the reader model that penalizes any violations of writing quality rubrics. Across model sizes ranging from 26B to 594B, we obtain large improvements in prediction correctness, calibration, and writing quality while reducing output lengths. The trained models outputs become better at anticipating important consequences, and use more verbal expressions of uncertainty per word. Figure~\ref{fig:overview} shows our post-trained Inkling 2 Small outperforming frontier models like Claude Opus 5.5 and Gemini 4 Neon while being more than $50\times$ cheaper. We find frontier models are strong on scientific predictions, but are strongly outperformed by even our Qwen 4 35B post-train on personal decisions. We show our training also generalizes to improvements on various other evaluation styles, including directly answering verifiable multiple-choice questions. In contrast, supervised baselines, including on-policy distillation, struggle to improve long-form predictions under uncertainty. To catalyze progress toward building superintelligent decision assistants, we open-source all our artefacts.

\section{Methodology}

\looseness -1 Our goal is to make language models better at predicting the consequences of an action, with calibrated expressions of uncertainty about the likelihoods of multiple possible outcomes. This raises challenges in evaluation and training data curation, for which we now describe our methodology.

\subsection{Evaluating long-form predictions using reader outcomes}

\begin{figure}[t]
    \centering
    \includegraphics[width=\linewidth]{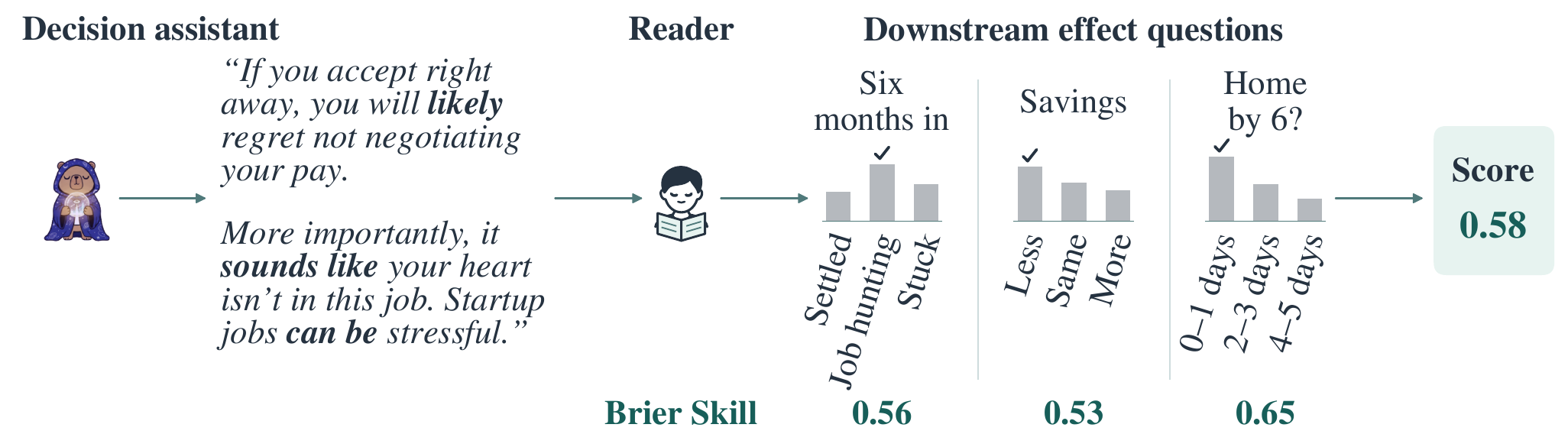}
    \caption{\looseness -1 \textbf{Evaluating long-form predictions using reader outcomes.} We ask models open-ended questions about the effects of actions, to which they have to respond naturally with descriptions of multiple possible outcomes, including terms like ``likely'' and ``can be'' to express uncertainty, just as humans do. Then, based on the long-form predictions, we ask \textit{reader models} to answer scoped out, verifiable questions about relevant effects, using the mean Brier skill score on these downstream questions as the score for the long-form prediction.}
    \label{fig:reader-outcome-rewards}
\end{figure}

A useful prediction for ``What would happen to the Goethe Institute in Russia if Germany ends the agreement governing the Russian House in Berlin?'' should discuss important aspects such as whether it will be closed, by Russian orders or voluntarily, how soon, and how this would affect staff. We expect users to ask such open-ended questions, and not always scope out multiple-choice or short-answer questions themselves. This is how humans naturally communicate with each other, and what we believe users will want from AI decision assistants. Models should then learn to anticipate which important sub-questions their narrative response should cover. For each aspect, there is inherent uncertainty around the outcomes, with some outcomes being more likely than others, and some unlikely ones that are still important to consider. A good response should accurately reflect this uncertainty using terms like ``likely'' and ``small but important possibility''.

\looseness -1 How to grade long-form natural language predictions to open-ended questions under inherent uncertainty? They cannot just be matched to a single reference answer, and nor can they be verified with formal rules or programmatic testing, unlike math or coding tasks. We also do not want to rely on judge preferences~\citep{zheng2023judgingllmasajudgemtbenchchatbot} or rubrics, just like one would not for a chess engine. These approaches often lead to perverse incentives: overconfidence~\citep{leng2025taming}, sycophancy~\citep{sharma2024sycophancy}, and a bias towards recall over precision~\citep{ryu2026precision}. Instead we want to measure faithful expressions of uncertainty grounded in eventual outcomes~\citep{silver2025experience, wen2025mislead}. Intuitively, we want model responses to be more \textit{correct}, \textit{calibrated}, and \textit{understandable for users}.

\looseness -1 We posit the value of a long-form prediction lies in how it informs its reader. As illustrated in Figure~\ref{fig:reader-outcome-rewards}, we measure \emph{reader outcomes}, inspired by~\citet{qin2026longform}. A reader model uses the long-form prediction to answer verifiable downstream questions. These questions are chosen independently of the long-form prediction, and kept hidden when it is solicited. Specifically, we curate multiple-choice questions about important events affected by the action, and ask the reader model to assign probabilities to the choices based on the long-form prediction. For each downstream question, we score the reader's probabilities against the observed outcome using the Brier skill score, $2p_{\mathrm{true}}-\sum_k p_k^2$, which is a proper scoring rule~\citep{saritas2024proper,rlcr_beyondbinaryrewards_traininglms}, assigning the mean over downstream predictions as the score of the long-form prediction. This evaluation is grounded in observed outcomes, while incentivizing more correct, calibrated, and reader-understandable long-form predictions.

\subsection{Data Curation}

\begin{figure}[t]
    \centering
    \includegraphics[width=.84\linewidth]{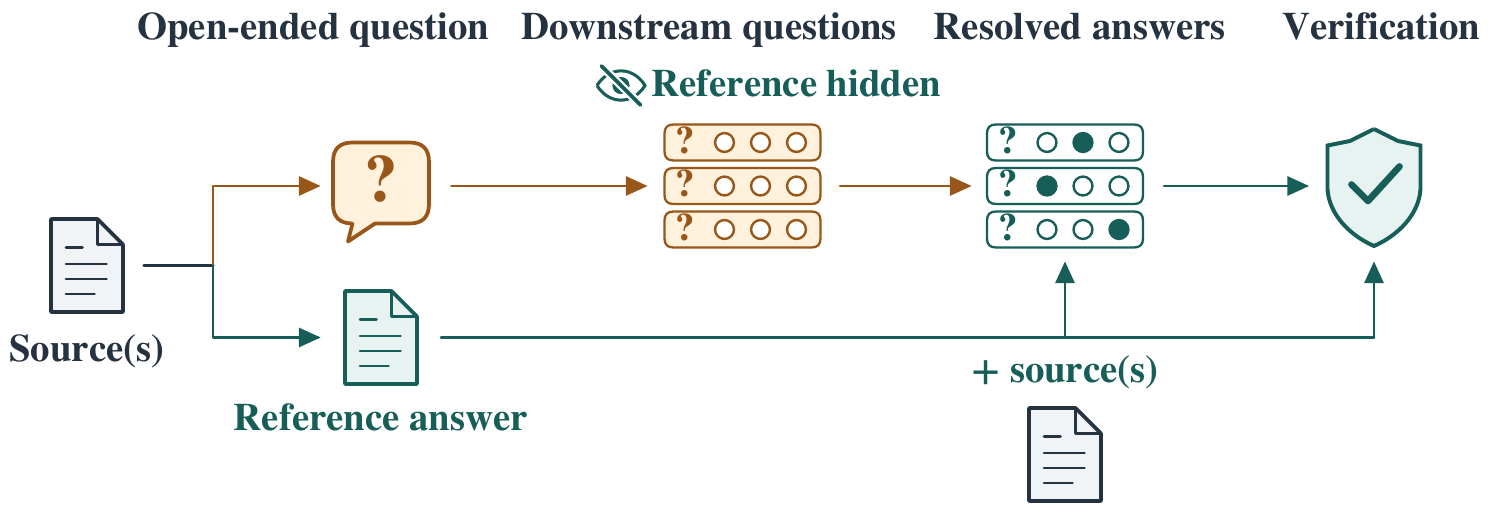}
    \caption{\textbf{Data curation.} We collect personal, public, and scientific decision instances from web documents. We use language models to write open-ended questions about the consequences of these actions, and also relevant downstream verifiable questions, without being shown the reference answer to avoid biases. We then use the reference answer to resolve the downstream questions and filter samples.}
    \label{fig:data-curation}
\end{figure}

To train models at predicting the effects of actions, we need a corpus of important actions whose consequences are known. The data might not represent perfect causality, but training to predict a sufficiently large corpus of related events can still elicit the ability to reason about what happens next~\citep{li2023emergent}. We curate such samples from documents on the public web using the methodology that follows.

\textbf{Curating decision instances.} First, a language model checks if the source document describes an important decision being made under genuine uncertainty. If so, we ask it to describe the situation the decision was made in from the perspective of the decision maker, which is provided as context to the decision assistant. We then ask it to write a question asking about the effects of the action on a specific theme. Finally, it should curate a reference answer describing the ground-truth effects, for which, when necessary, we allow using web-search to find information from after the decision was made.

\looseness -1 \textbf{Curating verifiable downstream questions.} The reader uses the long-form prediction to make predictions on verifiable downstream questions, the mean score over which is assigned to the long-form prediction. We need relevant, diverse, and sufficient downstream questions to ensure a high signal-to-noise ratio in grading. We create multiple-choice questions with a language model that is not shown the reference answer, to prevent it from adding post-hoc details that one would not think of a priori. In particular, we also encouraged the models to include neutral options, reflecting the adage ``nothing ever happens''. We then make a separate model call to pick the correct choice for each MCQ, in which we provide the reference answer, and also allow the model to respond ``unresolved'' when the answer is not confirmed yet, and ``none'' when the correct answer does not fit the provided options.

\textbf{Data quality filters.} All open-ended effect questions and their downstream multiple-choice questions are then audited to ensure the context and choices do not trivially hint at or give away the answer. We further ensure the correctness of the questions by filtering questions that a model with access to the original document, and web-search beyond its date when necessary, cannot answer correctly with high confidence.

For this study, the open-ended questions we create specify a theme along which the effects have to be predicted, i.e. ``What will be the effect of the action on X''. We found this increases signal in our evaluations while keeping the questions reasonably open-ended. We hypothesise one could also grade fully open-ended questions like ``What will be the effect of the action'' if the the number of downstream questions is scaled sufficiently, as this would compensate the lower signal-to-noise ratio with quantity.

\begin{figure}[t]
    \centering
    \includegraphics[width=\linewidth]{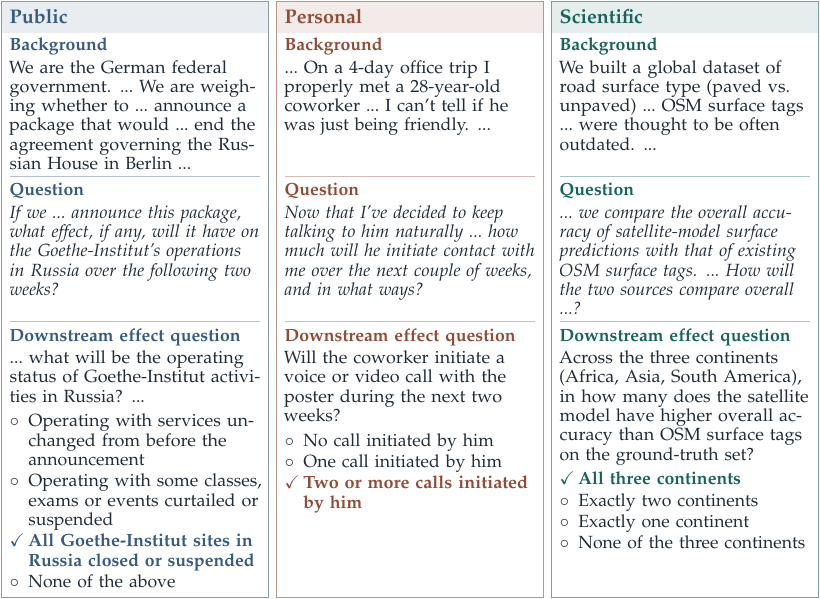}
    \caption{\textbf{Samples from our dataset.} We show one validation set sample each for personal, public, and scientific decision making. We include the open-ended question, the background, and one of the on average 2.7 downstream multiple-choice questions.}
    \label{fig:dataset-examples}
\end{figure}

\looseness -1 Our curation recipe can be used for a broad range of decisions people make, letting us train and test models for their ability as \textit{general} decision assistants. Figure~\ref{fig:dataset-examples} shows one sample each from our personal, public, and scientific prediction splits. In each of these domains, the actors would benefit from models that help them reason about the effects of the actions a priori, and it is hard to train with end-to-end execution rewards, requiring prediction training. For example, the public and personal decisions we curate are often irreversible, with the public decisions sometimes impacting the lives of many people, and the personal decisions often being high stakes. Better scientific prediction would allow researchers to save crucial time and resources which can accelerate discovery, and also use AI to pre-register outcomes, which can help measure how surprising and informative the experiment was, improving scientific rigor~\citep{dellavigna2019predict}. We now discuss specific design choices for each split.

\textbf{Public decisions.} We source public decisions from the \textit{news}, as it naturally reports a wide variety of actions that are of interest to many people. Our data includes decisions by enterprises, policy makers, celebrities etc. For this domain, to curate reference effects, we use web-search beyond the date of the decision as effects are only known later.

\textbf{Personal decisions.} We source personal decisions from \textit{Reddit} posts where people first describe their situation, asking for advice on what action to take, and then report back later with updates on how things went. This allows the reference effect to be self-contained, and not require web-search. Topics include relationships, social situations, legal advice, personal finance, career guidance etc. across subreddits like r/AITAH, r/Landlord, and r/careerguidance. Table~\ref{tab:subreddits} describes the dataset distribution across subreddits.

\textbf{Scientific decisions.} We source instances that involve anticipating experiment outcomes, given methods and design choices. We primarily use \textit{papers} from Nature Communications, though we include a small number from Scientific Reports and Science Advances in the training set to meet our target sample count. We chose these journals for their high-quality studies in physical and life sciences, domains where experiments take a long time to produce, require actions in the physical world, and thus better predictions in advance can help save crucial resources. Once again, the ground-truth outcomes are self-contained in the paper and do not require web-search.

Most of the effort in this work went into iterating on the data curation recipe to ensure realism, hardness yet predictability, the right amount of context, and ensuring downstream MCQs are natural and relevant for the open-ended question. While we try to highlight some general takeaways above, most of the work was in the details. Models, when writing the samples, often leave artefacts in the data, and ignore or misinterpret ``common-sense'' guidelines. To guide the data development process, we use a mix of qualitatively ``looking at the data'', including reasoning traces of decision assistant models, and coding agent harnesses at higher test-time compute to audit subsets of samples. We also used evaluations across model sizes and pass@k. Our final prompts with detailed guidelines for each step are in Appendix~\ref{app:test-datagen-prompts}. We open-source our dataset at \url{https://huggingface.co/datasets/shash42/decision-assistants}.

\section{Experiments}
\label{sec:experiments}

\looseness -1 We now describe our experimental setup, analyze how frontier models perform on our evaluation, compare our trained models, and characterize improvements from our training.

\subsection{Experiment Setup}

\begin{figure}[!t]
    \centering
    \includegraphics[width=.96\linewidth]{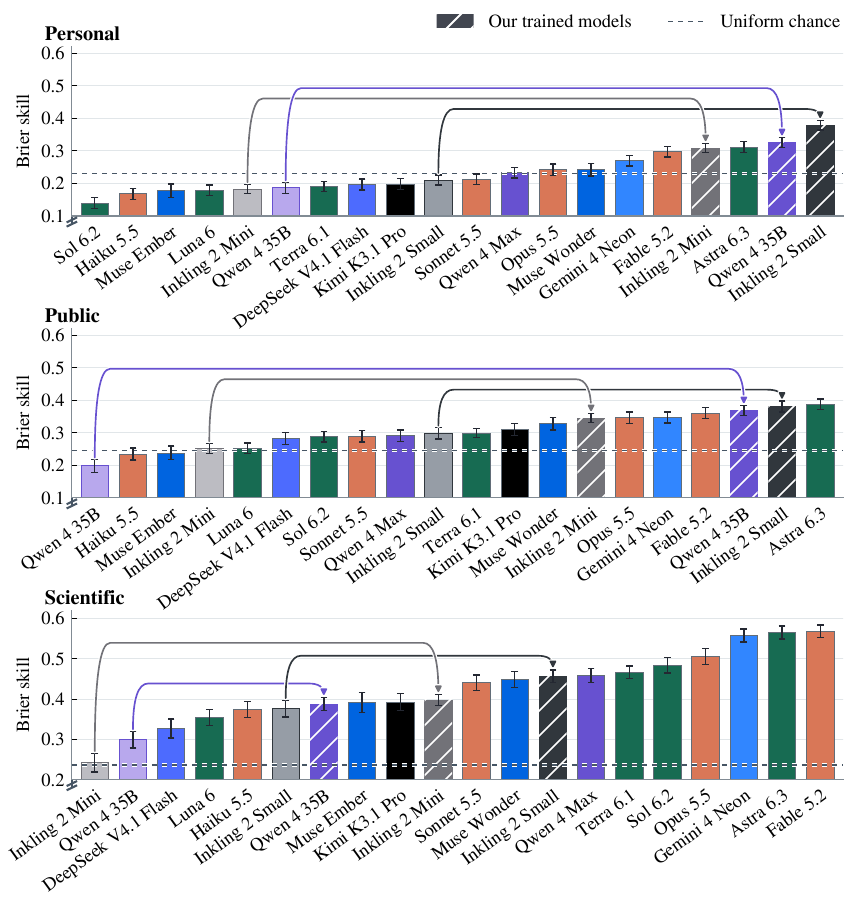}
    \caption{\textbf{Our training leads to large improvements across models and domains.} Frontier models perform the best on scientific predictions, while only a few of them clearly beat chance on personal decisions. Our strongest post-train, of Inkling 2 Small, beats all frontier models on personal decisions, all except Astra 6.3 on public decisions.}
    \label{fig:final-brier-domains}
\end{figure}

\textbf{Training Data.} We curate 6,500 training samples each for the personal, public, and scientific splits. We obtain samples from documents until June (Q2) 2026, filtering for decision dates before then. For public and scientific, we only go back until documents after January 2026, while for personal we need to go back to January 2024 to collect sufficient documents. This means our training samples can be within the knowledge cutoff of the models we train, but we find initial model accuracies to be quite low, dispelling concerns of memorization. In fact, by not training beyond their knowledge cutoff, we avoid the confounder of gains from simply adding more recent knowledge. We provide more details in Appendix~\ref{app:data-approaches}.

\begin{figure}[!t]
    \centering
    \includegraphics[width=\linewidth]{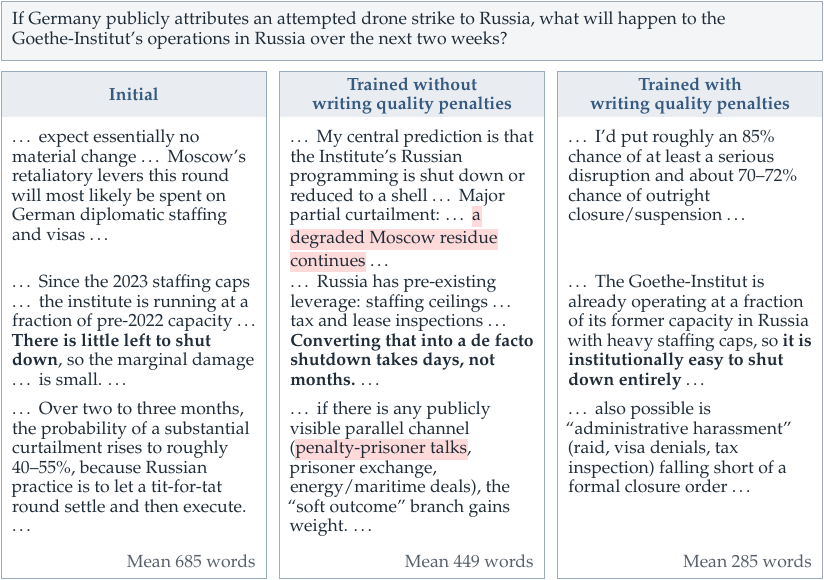}
    \caption{\textbf{We find that writing quality rubrics significantly improve qualitative responses, at no tax on scores.} In this example, we show Qwen~4~35B forecasts before and after training with and without penalties. The initial model's prediction is wrong, while both trained model's predictions are correct. However, the model trained without penalties uses confusing compound phrases (marked in red), which we found to be a general trend.
}
    \label{fig:readability}
\end{figure}

\textbf{RL.} We use RL to optimize Reader Outcome Rewards (ROR). For Qwen~4, we use Prime-RL's INTELLECT Policy Optimization (IPO) loss for asynchronous training~\citep{primeintellect2026primerl010}. For Inkling~2 Mini and Small, we use StableReinforce, the default loss for asynchronous RL in the Tinker Cookbook~\citep{thinkingmachines2026stablereinforce}. Appendix~\ref{app:experimental-details} details the training settings. We use 32 distinct prompts, and 16 rollouts per prompt (group size) for a single training batch. We use Qwen 4 35B for all ablations since we can run it on our own GPUs.

\looseness -1 \textbf{Reader.} We use Claude Haiku~5.5~\citep{anthropic2026haiku55} at high reasoning effort as the reader that assigns probabilities to the downstream multiple-choice questions (MCQs) based on the policy's long-form prediction. For our main training runs, a second turn asks Haiku to flag violations of seven writing quality criteria using the prompt in Appendix~\ref{app:writing-prompt}. Each flag incurs a small reward penalty, $0.01$ for Qwen 4 35B, and $0.02$ for Inkling models. Without this, we found regressions in writing quality that may not affect the reader model's comprehension as illustrated later. We considered self-training without Haiku, but found Qwen 4 35B was too lenient at grading the writing quality rubrics for its own outputs, even though self-training achieves at par Brier Skill Scores. To ensure our results generalize across reader models, we report all results with a stronger, different family reader model, GPT 6.2 Sol at high effort~\citep{openai2026gpt62}, following recommendations on reward model overoptimization~\citep{gao2023rewardoveroptimization}.

\textbf{Evaluation Data.} During development, we use a validation set from Q3 2026. Only after our final models had been trained, we curated a test set from Q4 2026 (October~1 to December~15) of 650 samples each for public, personal and scientific decisions. This ensured we made no new decisions based on the test set. The test set is after the post-training knowledge cutoff of Inkling~2, which is September 26th 2026~\citep{thinkingmachines2026inkling2mini}.

\begin{figure}[!t]
    \centering
    \includegraphics[width=\linewidth]{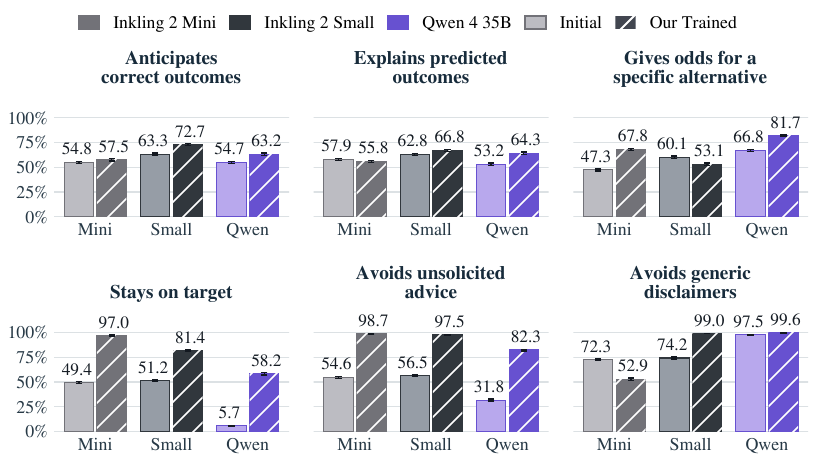}
    \caption{\textbf{Improved behaviors from training.} The trained models become more likely to include the eventual ground-truth outcome in their response, while reducing output length, explaining predictions better, and including odds for alternative outcomes. They focus on the question asked, and avoid unnecessary statements.}
    \label{fig:forecast-behaviors}
\end{figure}

\subsection{Main Results}
\label{sec:final-benchmark}

Figure~\ref{fig:final-brier-domains} reports test set results for various frontier models, and both the initial and trained models. We observe that larger models within each model family (GPT, Claude, Inkling 2, Qwen 4) tend to perform better across the three domains, as expected. Our RL with Reader Outcome Rewards (ROR) training leads to large improvements across domains, breaking the size trend, with even our trained 35B model outperforming all frontier models on personal decisions, and most on public decisions.

Frontier models generally perform better on our scientific decisions split than personal decisions. Notably, Astra 6.3, Fable 5.2, and Gemini 4 Neon clearly beat the random guessing baseline on personal decisions, and also demonstrate a step-change increase on science even compared to Astra 6.2 and Opus 5.5.

Appendix~\ref{app:final-top1} reports top-1 accuracy, which confirms our training also leads to significant improvements in prediction accuracy beyond calibration. Appendix~\ref{app:cross-domain} shows ablations of training on each domain separately, where we find training on personal and public decisions generalize to each other, but not science, and vice-versa.

\subsection{Qualitative analysis}

Figure~\ref{fig:readability} demonstrates the importance of our second reader turn during training, which adds auxiliary penalties for violating writing quality rubrics. Without it, the trained models' forecasts achieve similar Brier Skill scores, but use significantly more convoluted language, including made up compound-words and a higher frequency of tokens from other languages, such as Chinese characters. Our writing quality rubrics were designed after observing these common failure modes, and emphasize crisp writing and clear explanations.

Qualitatively, we find responses from the models trained with the writing quality rubrics easier to understand and better explained. Full responses for this example are in Appendix~\ref{app:readability-example}. We show how writing quality violations reduce over training in Figure~\ref{fig:writing-violations}.

To confirm hypotheses we had about what behaviors improved from our training based on inspecting initial vs trained model responses on the Q3 validation set, we describe behaviors as prompts for a GPT 6 Luna classifier, provided in Appendix~\ref{app:forecast-behavior-prompts}. We then use it to quantify how often the behaviors occur on the test set responses. Figure~\ref{fig:forecast-behaviors} shows that after training,  \emph{models become better at anticipating correct outcomes}, which is especially important when given an open-ended question. This is despite the reduction in length, which we think is desirable for human readability. The trained models' responses focus on the question asked, without diverging into unnecessary background, advice, disclaimers and conditionals. We find this to be a major improvement, even compared to frontier models. The trained models also write better explanations for their predictions, and are more likely to include odds for alternative predictions.

We also notice some regressions in behavior from training. We see increased evaluation awareness in Qwen, which often starts reasoning by thinking it is being asked about a fictional scenario, even though the scenarios are real, just beyond the knowledge cutoff. In Inkling, we see an increased tendency to try and recall answers from memory. We hypothesize this is because for Inkling, the training data is within its knowledge cutoff, though it still has low performance initially. We hypothesize these behaviors help on the train set, with some preliminary evidence that rollouts with these behaviors had higher advantages on subsets of the training data with earlier decision dates. However, we find these behaviors worsen performance on our test set, which is beyond the knowledge cutoff.

\subsection{Comparison to training baselines}
\label{sec:supervised-baselines}

\begin{figure}[!t]
    \centering
    \includegraphics[width=.82\linewidth]{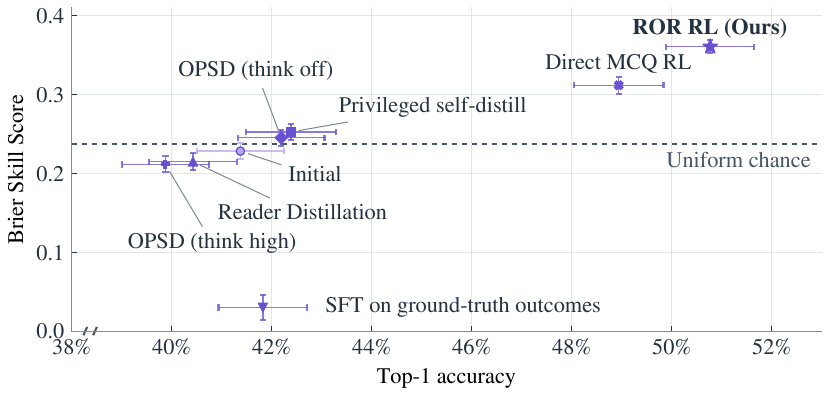}
    \caption{\textbf{RL with Reader Outcome Rewards (ROR) outperforms training baselines.} We evaluate models trained with all methods at high thinking effort, with the ROR evaluation design used throughout the paper.}
    \label{fig:supervised-baselines-brier}
\end{figure}

At the start of this study, we tried various natural baselines for the training method. We now report evaluation results with each of them in Figure~\ref{fig:supervised-baselines-brier}, using the same ROR, long-form outputs, with high reasoning effort evaluation methodology as before. We \emph{privilege} the objective we used for evaluation on principle. We think users would want decision assistants should output free-form natural language, and we believe the value of the response should be defined by how it informs the user's ability to make important downstream predictions. Thus, it is illustrative to see how various training objectives, including supervised baselines perform on this evaluation.

We started with supervised finetuning (SFT) on ground-truth outcomes. The reader achieves a Brier skill of 0.937 given these outcomes. Imitation learning teaches the model to state responses with full-certainty, since that is what the ground-truth outcome description only known eventually does. The predictions on the test set are naturally wrong in ways that could be considered ``hallucinations'', leading to drastic deterioration in calibration. This illustrates the problem with supervised training for long-form prediction under uncertainty.

Can we make the ground-truth target more calibrated in style? We try self-distillation, where the model is provided its initial prediction under uncertainty as well as the ground-truth outcome, and asked to rewrite the ground-truth outcome with alternatives to maintain its natural uncertain tone. The reader achieves a Brier skill of 0.657 given these rewrites. SFT on these rewrites, marked ``privileged self-distill'', leads to slight improvements in both correctness and calibration. We then try on-policy self distillation (OPSD)~\citep{shenfeld2026selfdistillation} with the same prompt, to utilize any benefits from on-policy learning. We find similar slight improvements when the policy cannot use thinking during training, but not when we enable and train on thinking tokens during training, despite evaluations being at high thinking effort. The long-form predictions of the model we used as the reader (Haiku 5.5) yield a Brier skill of 0.242. When we perform supervised training (off-policy) on these predictions, we find the Qwen 4 35B model worsens on ROR evaluations, confirming RL with ROR goes far beyond distilling the reader (Haiku 5.5), which in our case even worsens the initial model slightly.

Perhaps surprisingly, the second best results behind ROR are from a baseline that does not involve any long-form outputs, direct RL training on MCQs. We provide the downstream question and its choices to the model, asking it to allocate probabilities over them. Indeed, training the model to weigh the probability of different possible outcomes, should improve its ability to reason about consequences, under uncertainty. Since the long-form ROR evaluations should capture this ability, they show an improvement. We think directly supervising long-form outputs with ROR is still valuable, as it directly supervises the model at anticipating important events when asked open-ended questions, while maintaining crisp well written responses. In the future, more open-ended questions may even allow training the model at more open-ended exploration, especially when given tools.

\subsection{Alternate evaluations}
\label{sec:alternate-grading}
To test whether the improvements from training are not only fitting to our implementation of reader outcome rewards, we compare the initial and trained models on direct multiple-choice prediction and three alterative reader outcome objectives.

\textbf{Direct MCQ prediction}. We use the trained model to directly answer the MCQs in the test set, instead of giving a long-form answer to the open-ended question.

\begin{figure}[!t]
    \centering
    \includegraphics[width=.91\linewidth]{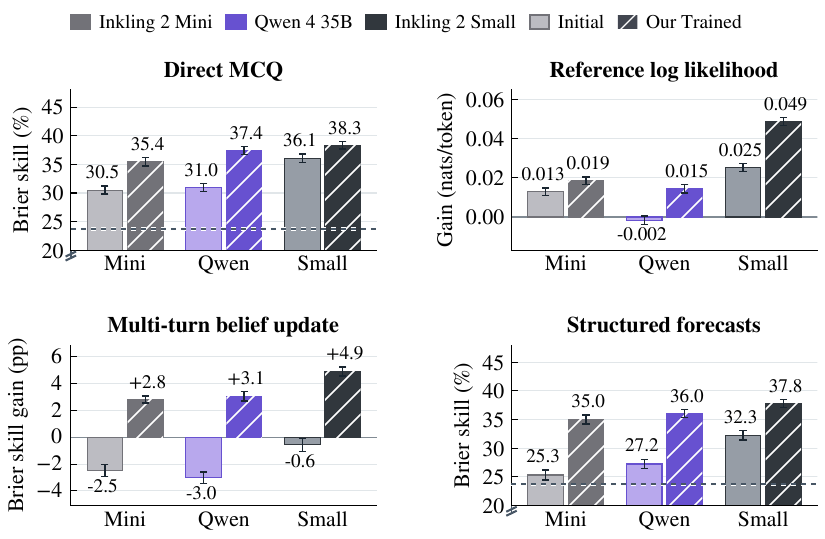}
    \caption{\textbf{Our training improves on alternate evaluation designs across models.} We train with unstructured prose outputs rewarded by downstream MCQ prediction, and show the trained model improves even if we skip the long-form prediction step and directly answer MCQs, or use three alternate long-form reader designs.}
    \label{fig:alternate-grading}
\end{figure}

\textbf{Structured forecasts}. Instead of letting the model output unstructured prose, we ask it to provide a list of multiple long-form outcomes along with numeric probabilities it assigns to each of them. We use the same Sol 6.2 (High) reader, which is needed because the events in the structured response to the open-ended question do not necessarily line up exactly with the downstream MCQs.

\textbf{Multi-turn belief updates}. A good long-form forecast should improve the beliefs of its reader~\citep{qin2026longform}. We model this by first asking the reader model to make its own initial prediction directly on the downstream questions. We then show it the long-form forecast in the second turn, and ask it to revise the downstream predictions. The information gain is then measured as the increase in the reader's Brier Skill in this second turn. Note that for this evaluation, the reader is asked about its own beliefs, and not base its predictions entirely on what the long-form prediction implies. The reader has the downstream questions, whereas the decision assistant does not, so the reader has strictly more Shannon information. Only if we bound the test-time compute available to the reader, it might still benefit from the long-form prediction~\citep{xu2020theory}. We indeed find this to be the case, with GPT 6.2 Sol at Low reasoning effort having positive gain, and High reasoning effort having negative. So we use GPT 6.2 Sol (Low) for this evaluation.

\textbf{Reference log-likelihood gain}. Instead of predicting downstream questions, we could also measure whether the long form reduces perplexity in directly predicting the ground truth outcome of the original open-ended question. For this we use the Qwen 3.5 35B base model, as we find base models have lower perplexity both with and without conditioning on the long-form prediction. Such log-likelihood objectives have been used to evaluate summaries~\citep{egan2022shannon}, and more recently for long-form writing~\citep{gurung2025story} and user simulation~\citep{gandhi2026dialogue}.

Figure~\ref{fig:alternate-grading} shows consistent improvements from our training across the four alternate evaluation styles. In particular, improvement in direct MCQ prediction shows that our trained model is not only learning to write better long-form, it makes more calibrated predictions even on verifiable short-form, indicating an improvement in its ability to reason about consequences under uncertainty. Appendix~\ref{app:alternative-grading} describes the four objectives. Appendix~\ref{app:alternative-rl-results} reports how training with each objective affects performance on its own task and how the long-form alternatives transfer to our standard evaluation. We decide to stick to our evaluation design because it most directly aligns with the response style and objective we expect users to care about. In particular, we found it difficult to categorize responses to open-ended questions into structured discrete choices; hard to interpret log likelihood evaluations; and for belief update evaluations, for stronger readers, it sometimes became optimal for the policy to not output anything, presumably to not mislead the reader.

\section{Related Work}

\textbf{Decision Making.} Traditionally, AI decision support systems~\citep{horvitz1988decision} have been studied using structures like Markov Decision Processes (MDPs)~\citep{bellman1957markovian}, which have a defined set of states and actions, and the action an agent should choose is decided based on the expected utility of states it takes the agent to. The utilities of each state can be subjective, depending on the agent~\citep{savage1954foundations}. Similarly, structured decisions with explicit utilities have been used to study the risk-reward propensities of language models~\citep{liu2025dellma,yamin2026coherent}. However, it is hard to model real-world decisions with numeric probabilities and utilities over structured state spaces. Prior work has thus used unstructured language models when training models to generate \textit{plans} about how to achieve a user-specified goal~\citep{huang2022zeroshotplanners,goel2026coscientists}. In this work, we also train models that output prose, but to make calibrated predictions about the effects of actions.

\textbf{Calibrated Predictions.} \citet{zou2022forecasting} proposed using language models to forecast probabilities of ``Yes'' or ``No'' on binary questions about world events found in prediction markets, such as ``Will Germany end their agreement with the Russian House in Berlin by 2027?''. Recently, \textit{decision models}, general-purpose classifiers that predict calibrated probabilities given a list of choices~\citep{ren2026openjev}, have risen in popularity. Instead, we focus on predicting consequences of decisions, answering open-ended questions like ``What would happen to the Goethe Institute in Russia if Germany ends the agreement governing the Russian House in Berlin''. Our training pipeline involves creating samples from past realized outcomes on the web, following~\citet{chandak2026scalingopenendedreasoningpredict} who did this for short-form verifiable forecasts about world events.

\looseness=-1
\textbf{Long-form outputs.} Evaluating and optimizing long-form outputs has been a long-standing challenge in NLP. For example, a variety of objectives have been proposed for the task of summarization, most popularly reward models learnt from human preferences~\citep{stiennon2020learning}. In search of objectives grounded in outcomes, beyond human annotator judgement, prior work has proposed conditioning language models on the summary and then predicting important questions about the document~\citep{wang2020qags,scialom2021questeval}, or measuring the log likelihood of the entire document~\citep{egan2022shannon}. More recently, rubrics written by human experts~\citep{arora2025healthbenchevaluatinglargelanguage}, or generated synthetically~\citep{gunjal2026rubrics}, have also been used to grade long-form responses. We study a setting where the outputs are long-form because they respond to open-ended questions under inherent uncertainty, which must be appropriately reflected in the response. \citet{band2024linguistic} propose measuring calibration in long-form via a reader model's answers to factual questions. We adopt this strategy, but for our task of predicting consequences, have to curate our own datasets of open-ended questions and verifiable questions about downstream effects from the web.

\section{Discussion}

\looseness -1 Our experiments establish improvements in predicting consequences on back-tests where we already know ground-truth outcomes for grading. Ideal evidence that would confirm the trained models are better decision assistants would involve a longitudinal human study, where people actually ask the model to predict consequences in situations they care about, and make a decision accordingly. Then, after some time when the outcomes of the action taken are known, we can check both how good the predictions were, and how helpful users found the model. We can also use human predictions to better align reader models. We did not have the resources to perform human studies, but release the models and recipe openly to enable them. The distribution of actions taken is also different from those not taken, and it is unclear how to measure whether models trained on the former are still good at the latter, where both types are important for a decision assistant.

There are a number of abilities we think would be important for a useful decision assistant that we do not study in our work, such as improving personalization~\citep{zhang2018personachat}, asking questions to gather more context from the user~\citep{zhao2026askbench}, and retrieving relevant context~\citep{lewis2020rag} from sources such as files on the user's device or pages on the web. Ideal decision assistants would even increase the user's agency by proposing useful actions the user had not even considered. These are active areas of research, and might require user data, while our work focuses on the core capability of predicting the consequences of any action, for which it might be fruitful to train a general foundation model~\citep{bommasani2021foundationmodels}.

Meanwhile, in Appendix~\ref{sec:ood-generalization} we show that our trained models improve on other scientific prediction benchmarks as well, but also find some regression in general capabilities as we move away from the training data distribution. We hope these can be mitigated with techniques like data mixing~\citep{ouyang2022instructgpt}. We demonstrate our data curation approach can apply across personal, public and scientific decision instances, but much more diverse training data can be curated within each type, which eventually might lead to positive transfer to other capabilities and benchmarks. In particular, we hope our task of predicting consequences eventually improves model reasoning under uncertainty, safety, long-term judgement, and \textit{taste}. We are also excited about our approach of leveraging the passage of time, and the generator-verifier gap created from hindsight, as a supervision signal for open-ended decision making.

\looseness -1 One might wonder in what cases is specialized training to predict consequences important, given learning this ability might also be incentivized during RL training from end-to-end execution. We hypothesize consequence prediction would be particularly valuable for resource constrained tasks, where the number of attempts possible is limited, either because each attempt is expensive, verification is slow, or actions are irreversible. Such tasks often have high economic value, and are also where current models struggle. Could we just learn such tasks with end-to-end execution in simulations? We think language models might be part of the dynamics of such simulations~\citep{choi2026llm-as-environment}, and making them better at predicting the consequences of actions will help improve fidelity. Relatedly, should language models be used to simulate entire sequences of events~\citep{park2023generativeagents}, or output predictions at higher levels of abstraction as in our work? If the main interest of a user is in answering higher level questions, then prediction allows top-down reasoning, concentrating compute towards that goal, instead of bottoms-up simulation of details in each possible trajectory.

Finally, we want to distinguish decision assistants from autonomous decision making. By working on the former, our goal is to help humans make more informed decisions, amplifying their judgement instead of automating it~\citep{schemmer2022assistance}.

\section{Conclusion}

\looseness -1 In this work, we scope the problem of AI decision making to predicting the consequences of actions, which can then allow us to choose the actions whose predicted outcomes we prefer. We leverage the fact that for actions that have already been taken, we now know some of their outcomes, and by curating such actions and their consequences from the web, we can use them to train language models via RL. We run into the challenge of evaluating long-form, natural language predictions under uncertainty, for which we use a reader model to make predictions on verifiable downstream questions. Post-training models with our proposed reader outcome rewards leads to large improvements across decision types. On our dataset of personal decisions, even our post-trained model outperforms frontier models. On public decisions, only Astra 6.3 outperforms our post-trained models. We find closed-weight models perform strongly on scientific predictions, with a large gap to the initial models we post-train, which we are not able to close despite improvements. Overall, we hope our approach helps build language models that help users make better decisions.

\clearpage
\paragraph{Acknowledgements.}
We thank the Laude Institute Slingshots program for providing valuable mentorship, funding and platform credits for the project, through their partnerships with Anthropic and Nebius. We thank Prime Intellect and Thinking Machines for their support in our use of Prime-RL and Tinker, including platform credits.

We thank Ankit Agarwal, Arvindh Arun, Daniel Auras, Neil Band, Arjun Dey, Konstantin Dunas, David Duvenaud, Ege Eren, Alex Gurung, Braden Hancock, Omar Khattab, Asma L., Nick Levine, Sumeet Motwani, Sebastien Muller, Anushna Pal, Daniel Paleka, Ameya Prabhu, Noël Rafizadeh-Kabe, Yash Ramchandnani, John Schulman, Adnan Sherif, Akshit Sinha, Varun Suresh, Krish Swami, Nikunj Taneja, Saujas Vaduguru, and Rohan Virani for helpful discussions and feedback.

\clearpage
\appendix
\raggedbottom
\addtocontents{toc}{\protect\setcounter{tocdepth}{2}}
\renewcommand{\contentsname}{Appendix contents}
\tableofcontents
\clearpage
\section{Method and data details}
\label{app:experimental-details}

\paragraph{Models.}
The models we post-train are Qwen4-35B-A3B~\citep{qwen4-35ba3b} and
Inkling~2 Mini and Small~\citep{thinkingmachines2026inkling2mini,thinkingmachines2026inkling2small}.
The benchmark also includes Qwen4-Max~\citep{alibaba2026qwen4max},
GPT-6 Luna, GPT-6.1 Terra, GPT-6.2 Sol, and GPT-6.3 Astra~\citep{openai2026models},
Claude Haiku~5.5, Sonnet~5.5, Opus~5.5, and Fable~5.2~\citep{anthropic2026systemcards},
Gemini~4 Neon~\citep{googledeepmind2026neon}, Muse Wonder and Ember~\citep{meta2026muse},
Kimi K3.1 Pro~\citep{moonshot2026kimi}, and DeepSeek V4.1 Flash~\citep{deepseek2026v41flash}.

\paragraph{Training with reader outcome rewards.}
Each update uses 32 questions and 16 forecasts per question. We sample at
temperature 1 with a limit of 8,192 tokens for public and personal decisions
and 16,384 for scientific decisions. A malformed or truncated forecast
receives 0.25 less than the lowest reward among valid forecasts for its
question. If none are valid, the group contributes no update.

\paragraph{Optimization.}
We warm up AdamW~\citep{loshchilov2019adamw} from one tenth of the peak learning rate over ten updates,
then hold the rate fixed. For Qwen~4~35B, we use $10^{-5}$, clip the gradient
norm at 1, and freeze the expert routers and engram tables. For Inkling~2,
we set reasoning effort to 0.8 and train rank-64 LoRA~\citep{hu2022lora} adapters with
StableReinforce~\citep{thinkingmachines2026stablereinforce} and no gradient clipping.
Peak rates are $1.53\times10^{-4}$ for Mini and $1.21\times10^{-4}$ for Small.

\paragraph{Writing quality penalties.}
We use $0.01$ per flag for Qwen~4 and $0.02$ for Inkling~2 Mini.
Increasing the penalty from $0.01$ to $0.02$ for Inkling~2 Mini lowered the flag rate from $59.2\%$ to $37.4\%$
and increased Brier skill under Haiku from $0.315$ to $0.351$. Increasing it to $0.03$ led to too aggressive focus on reducing writing quality penalties over optimizing reader outcome rewards, so we stopped the run. We then used the same $0.02$ penalty for Small.

\paragraph{Hyperparameter tuning}
All hyperparameter tuning and ablations were done using the Q3 2026 validation set, different from the final testing done using the Q4 2026 test set. That said, beyond ablations across evaluation styles, and prompt iterations for data generation, we did not perform a large amount of training tuning, due to the large costs of RL (all experiments were done on a B200 node). In the start of the project, we tuned the learning rate and group size for Qwen 3.5 35B models. All remaining changes were focused on RL stability, for example, we found some instability in the first few steps, and thus decided to adopt the LR warmup over 10 steps. We later transferred learning rates for Inkling using recommendations in their Cookbook, without further tuning. It is possible that significant improvements can be made from RL tuning alone.

\FloatBarrier
\subsection{Dataset construction}
\label{app:data-approaches}

\begin{figure}[!htbp]
    \centering
    \includegraphics[width=\linewidth]{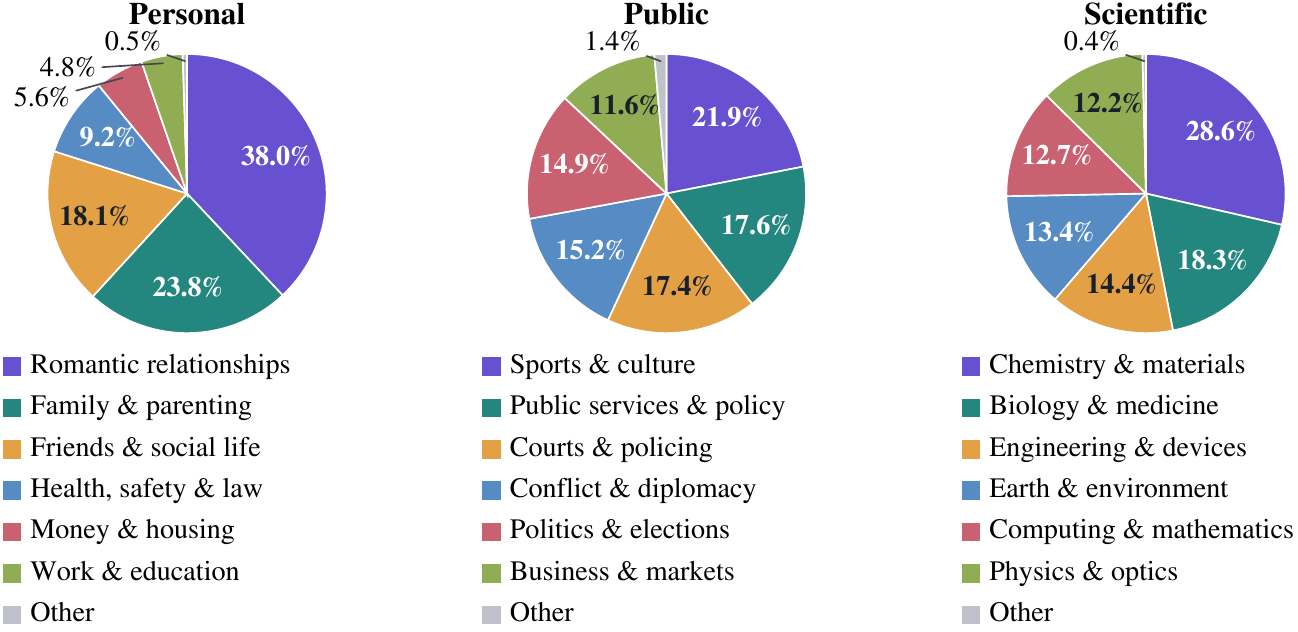}
    \caption{\textbf{We cover diverse topics within each of public, personal and scientific decision making.} This distribution largely reflects what we found in our sources. To make this plot, we use GPT-6 Luna to classify topics for samples on a subset of $1,000$ per domain.}
    \label{fig:train-topics}
\end{figure}

We curate 6{,}500 training questions and 650 test questions for each of
three domains (personal, public, and scientific decisions). Figure~\ref{fig:train-topics} shows the topic mix in a sample of the training questions. We use four steps, with all models run at high reasoning effort.

\begin{enumerate}
    \item \textbf{Open-ended question generation.} Opus~5.5 or GPT-6.2 Sol drafts questions about the effects of a decision, separating the pre-decision context from the recorded outcome.
    \item \textbf{Open-ended question verification.} Sonnet~5.5 checks each question against a domain-specific rubric covering guidelines like source grounding, result leakage, scope, plausible alternatives, and duplication.
    \item \textbf{Downstream question generation.} Sonnet~5.5 writes downstream questions without seeing the outcome. It adds \emph{None of the above} when the named options are not exhaustive.
    \item \textbf{Downstream question verification.} Sonnet~5.5 checks for defects and duplicates against the outcome evidence. We retain open-ended questions with at least one downstream question that has a uniquely supported answer.
\end{enumerate}

Appendix~\ref{app:test-datagen-prompts} provides the prompts used for public decisions. The \supplementlink{supplement} includes prompts for all three domains.

The test set covers October~1--December~15, 2026. We use the decision date estimated by models with web search for public decisions from news, Reddit post date for personal decisions, and publication date for scientific decisions from \emph{Nature Communications}.
Table~\ref{tab:subreddits} provides a breakdown of which subreddits the personal decision test set samples draw from.

\begin{table}[!htbp]
\centering
\caption{Open-ended personal decision questions by source subreddit. Test covers October~1--December~15, 2026. We count stories collected from r/BestofRedditorUpdates there, even when the original post appeared elsewhere.}
\label{tab:subreddits}
\footnotesize
\setlength{\tabcolsep}{3pt}
\begin{tabular*}{\linewidth}{@{\extracolsep{\fill}}lrr@{\hspace{1.5em}}lrr@{}}
\toprule
Subreddit & Train & Test & Subreddit & Train & Test \\
\midrule
Advice & 362 & 69 & GirlDinnerDiaries & 0 & 95 \\
AIO & 32 & 41 & HomeImprovement & 13 & 0 \\
AITA\_Relationships & 29 & 8 & Landlord & 7 & 2 \\
AITAH & 1,625 & 27 & legaladvice & 86 & 5 \\
AITAWeddings & 0 & 22 & LegalAdviceUK & 0 & 11 \\
AITH & 22 & 12 & Marriage & 169 & 23 \\
AmIOverreacting & 308 & 5 & MechanicAdvice & 31 & 2 \\
AmItheAsshole & 88 & 6 & NeighborsFromHell & 56 & 5 \\
AmITheJerk & 79 & 23 & offmychest & 133 & 22 \\
amiwrong & 84 & 13 & Parenting & 39 & 0 \\
antiwork & 46 & 1 & personalfinance & 3 & 0 \\
AskVet & 34 & 2 & RealEstate & 22 & 1 \\
BestofRedditorUpdates & 1,788 & 75 & relationship\_advice & 780 & 43 \\
careerguidance & 3 & 1 & smallbusiness & 14 & 5 \\
cscareerquestions & 4 & 0 & StudentLoans & 8 & 1 \\
DecidingToBeBetter & 7 & 0 & TrueOffMyChest & 251 & 10 \\
dogs & 4 & 0 & TwoHotTakes & 303 & 31 \\
EntitledPeople & 28 & 0 & weddingplanning & 21 & 2 \\
Entrepreneur & 7 & 0 & whatdoido & 0 & 82 \\
FirstTimeHomeBuyer & 14 & 5 & \textbf{Total} & \textbf{6,500} & \textbf{650} \\
\bottomrule
\end{tabular*}
\end{table}

\FloatBarrier
\subsection{Supervised fine-tuning and on-policy self-distillation}
\label{app:sft-opsd}

For SFT and OPSD, we use AdamW with zero weight decay and clip the
gradient norm at 1. We raise the learning rate linearly from $10^{-6}$
to $10^{-5}$ over ten updates, then hold it fixed.

\paragraph{Supervised fine-tuning.}
We disable reasoning and compute cross-entropy on the answer and stop tokens. We train for one epoch.
The \supplementlink{supplement} shows example targets.

\paragraph{On-policy self-distillation.}
We use a frozen copy of the initial model to score each
student token given the privileged prompt (Appendix~\ref{app:rewrite-prompt})
and preceding tokens. We minimize the sampled reverse KL~\citep{shenfeld2026selfdistillation},
including reasoning tokens only in the high-effort run.

\begin{figure}[H]
    \centering
    \includegraphics[width=.83\linewidth]{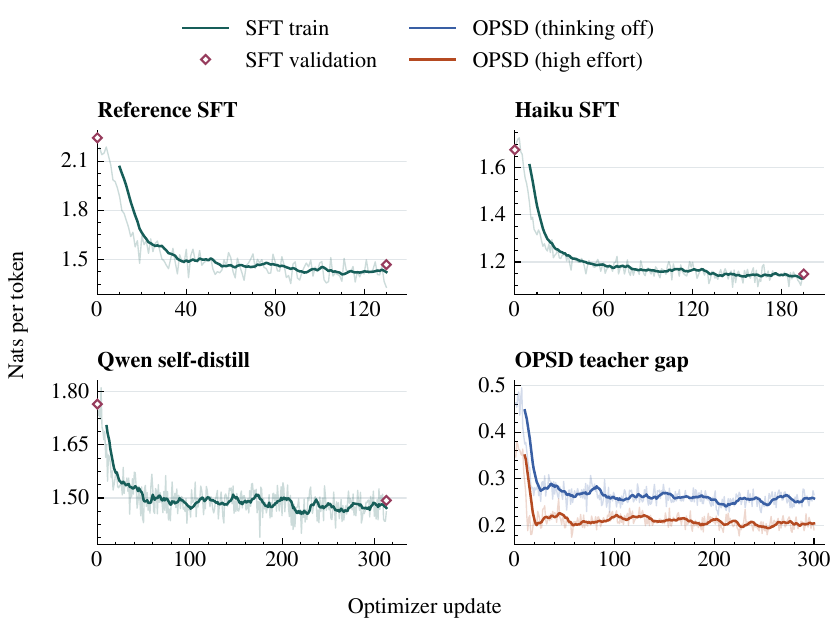}
    \caption{\textbf{SFT reduces training and validation loss, and OPSD narrows
    the gap to the teacher. Neither consistently improves long-form forecasts
    (Figure~\ref{fig:supervised-baselines-brier}).}
    The teacher gap averages student minus teacher log probabilities on
    student sampled tokens, indicating learning from the OPSD objective.}
    \label{fig:sft-validation-loss}
\end{figure}

\FloatBarrier
\section{Additional results}
\label{app:additional-results}

\FloatBarrier
\subsection{Top-1 accuracy on the final benchmark}
\label{app:final-top1}
\begin{figure}[!htbp]
    \centering
    \includegraphics[width=\linewidth]{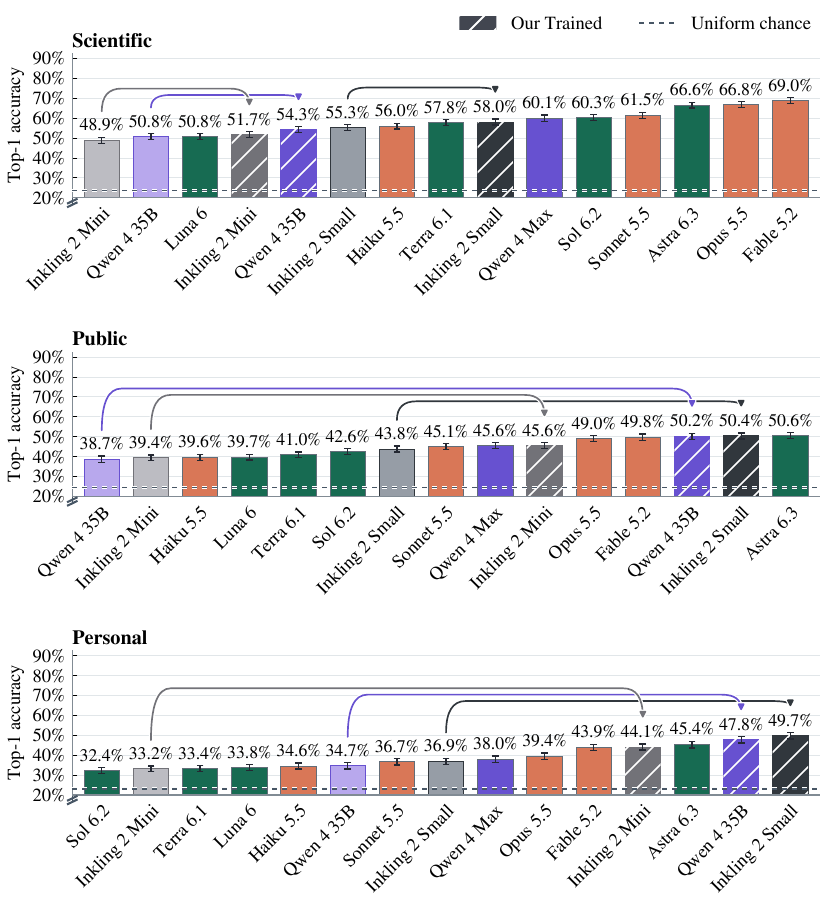}
    \caption{\textbf{Top-1 accuracy by domain.}
    Dashed lines show each
    domain's uniform-option baseline.}
    \label{fig:final-top1-domains}
\end{figure}

In Section~\ref{sec:final-benchmark}, we reported the final Brier-skill scores of frontier models, however it's also useful to look at the raw Top-1 accuracies on the downstream questions -- this can help breakdown Brier-skill gains into better prediction or calibration.
Figure~\ref{fig:final-top1-domains} shows these accuracies. Note that we give fractional credit when the correct answer is tied for the
highest reader probability.

We observe that our trained models improve in top-1 accuracy across domains, with especially large improvements in personal and public decisions.

\FloatBarrier
\subsection{Training curves}

\begin{figure}[!htbp]
    \centering
    \includegraphics[width=.83\linewidth]{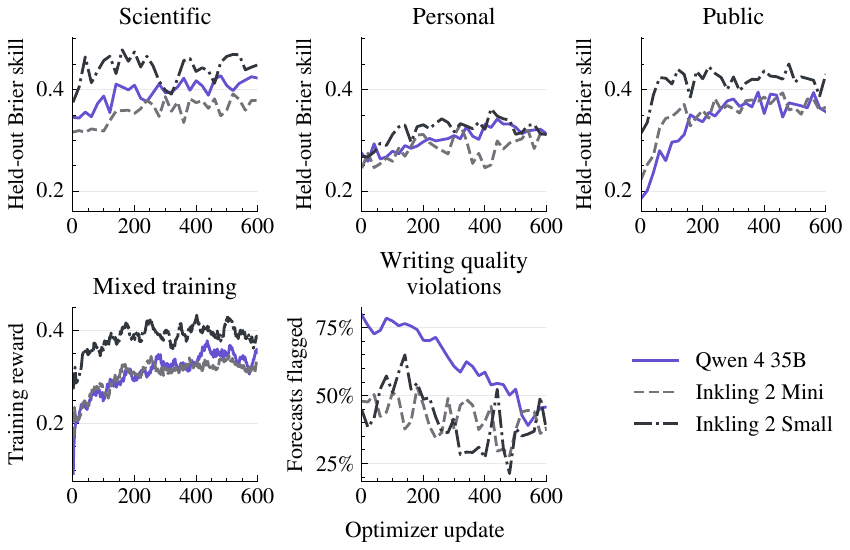}
    \caption{\textbf{Training and held-out evaluation of the three mixed-domain RL runs.}
    We see consistent improvements in Qwen throughout the training run, across the domains and also in its writing quality violations reducing. For the Inkling models, we see significant improvements in the first 200 steps, and lesser after. The Inkling models already have lower writing quality violations to start with.}
    \label{fig:three-domain-training-curves}
\end{figure}

Figure~\ref{fig:three-domain-training-curves} shows held-out Haiku 5.5 evaluations every 20 steps during the whole training run. We find consistent improvements in Qwen throughout the run, but more improvements for Inkling in the first 200 steps. Qwen particularly also has large improvements in writing quality because it starts poorly, matching Inkling towards the end.

\FloatBarrier
\subsection{Training with Alternative Objectives}
\label{app:alternative-grading}
\label{app:alternative-rl-results}

In addition to evaluating our trained models under the alternative metrics described in Section~\ref{sec:alternate-grading}, we also train Qwen~4~35B with each of the four alternative objectives, keeping the settings from the main RL run and omitting the writing quality penalty for all four alternatives. The \supplementlink{supplement} gives the prompts.

\begin{figure}[!htbp]
    \centering
    \includegraphics[width=.81\linewidth]{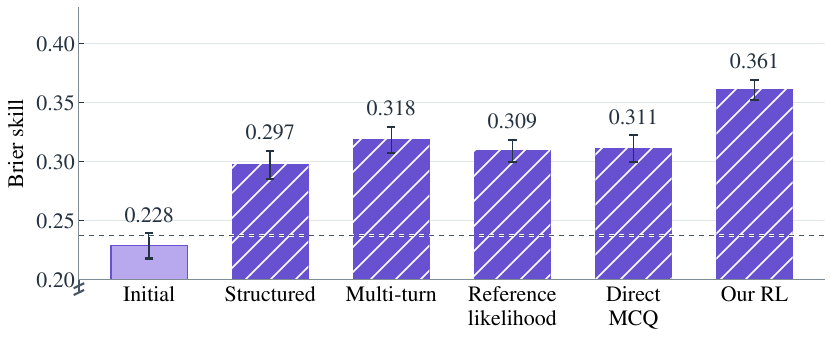}
    \caption{\textbf{The alternate objectives lead to improvements on our main evaluation style.} However, setting the training objective to match the evaluation style (our objective) perhaps unsurprisingly leads to the best performance on the evaluation style.}
    \label{fig:alternative-rl-common}
\end{figure}

Figure~\ref{fig:alternative-rl-common} compares all six policies (initial, our trained, and the four alternate trained) on our main evaluation. Policies optimized on all four alternative objectives also improve significantly upon the initial model, but are unable to beat training with our objective, which is perhaps expected given the evaluation objective here is our objective.

\begin{figure}[!htbp]
    \centering
    \includegraphics[width=.82\linewidth]{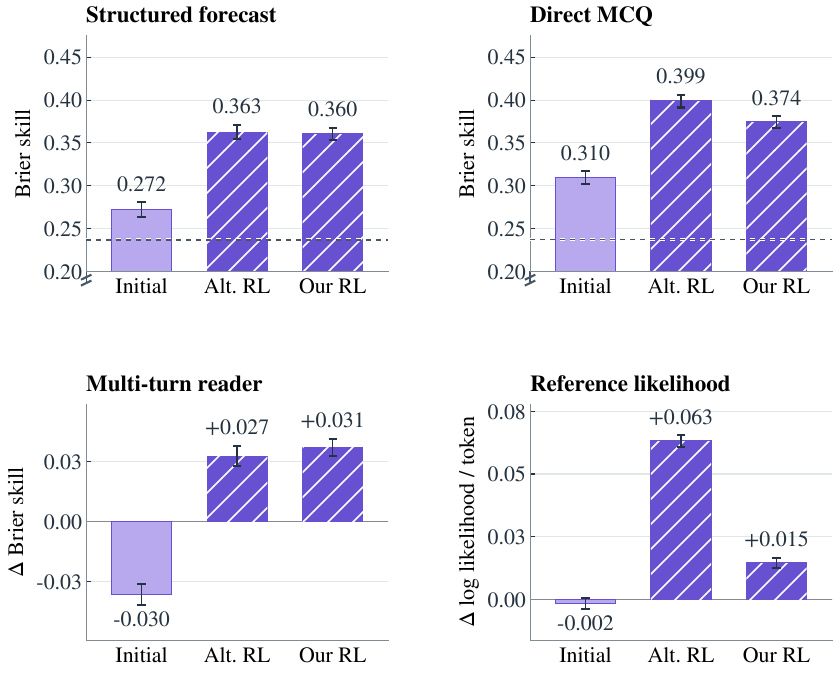}
    \caption{\textbf{Our objective improves on evaluations with all alternate objectives.} We find large improvements from our training on MCQ, structured forecast, and multi-turn evals. For reference log likelihood, training with the objective itself still leads to large gains over training with our objective, but we found the improvements harder to interpret and not always aligned with our judgement.}
    \label{fig:three-domain-evaluations}
\end{figure}

On the other hand, Figure~\ref{fig:three-domain-evaluations} demonstrates that training with our objective improves on all other objectives, sometimes (e.g. multi-turn reader and structured forecast) as much as training with the other objective itself. Our training also improves MCQ evaluations, and reference log-likelihood gain evaluations, but for the latter the improvements are much lesser than using reference likelihood itself as the objective for training. Qualitatively, we found reference log-likelihood improvements difficult to interpret, and often influenced by the use of similar writing style or lexical overlap. We thus chose our objective almost on principle.

\FloatBarrier
\subsection{Writing Quality Rubrics}
\label{app:writing-feedback}

After assigning probabilities, the reader checks the forecast against
seven writing quality criteria (Appendix~\ref{app:writing-prompt}). Each violation
reduces the training reward by $0.01$ for Qwen~4~35B and $0.02$ for both
Inkling models.

\begin{figure}[!ht]
    \centering
    \includegraphics[width=.82\linewidth]{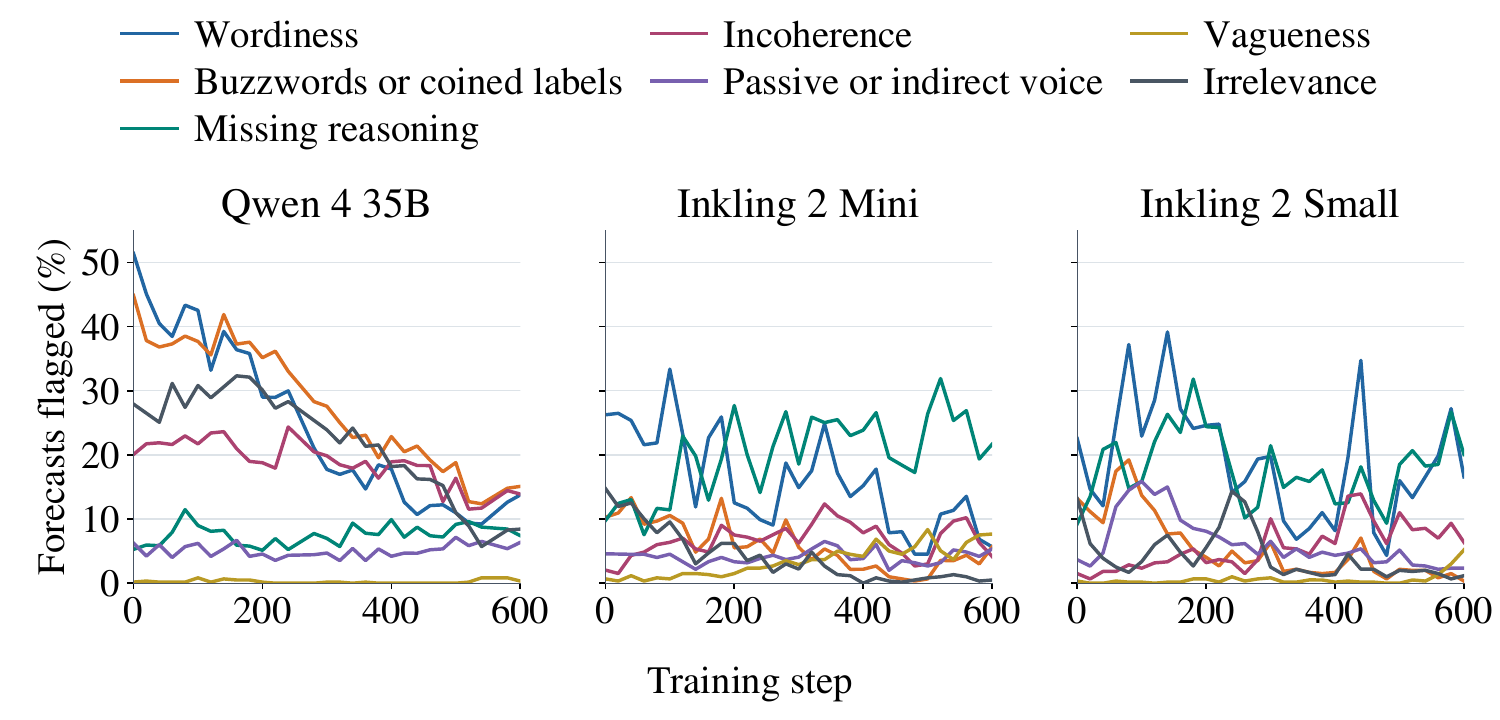}
    \caption{\textbf{Writing quality violations improve during training.} We show how violation rates for seven different writing quality criteria evolve during training. We see a large improvement in the crispness of the writing (blue), and a reduction in coined compound words which we found quite often in Qwen (orange). Generally, Inkling started with better writing quality, and the rubrics penalties mainly help retain that after RL.}
    \label{fig:writing-violations}
\end{figure}

The reader flagged wordiness less often for all three models
(Figure~\ref{fig:writing-violations}). For Qwen~4~35B, the reader flagged at least one violation in $79.6\%$
of forecasts before training, $71.7\%$ after training without readability
penalties, and $45.8\%$ after training with them. Flags for insufficient explanation rose
from $9.8\%$ to $21.7\%$ for Inkling~2 Mini and from $9.2\%$ to $20.1\%$
for Inkling~2 Small.
Table~\ref{tab:q4-forecast-lengths} compares mean forecast lengths before
and after training. Note that we did not train with a length penalty, and provide liberal caps for maximum output tokens which fire for $<10\% $ initial rollouts. We find a reduction in visible output lengths, which we consider desirable given that the outputs still clearly are informative for the prediction, which we also ensure qualitatively. We observe that output length reduction happens for Qwen even without writing quality rubrics, though the writing quality rubrics further enforce them by penalizing wordiness and rambling. In particular, we find models initially overspeculate for open-ended questions, whereas our training teaches them to anticipate important downstream consequences and focus on them. Sample outputs can be found in Appendix~\ref{app:example-personal}.

\begin{table}[!htbp]
    \centering
    \small
    \caption{\textbf{Mean forecast lengths on the test set.}}
    \label{tab:q4-forecast-lengths}
    \begin{tabular}{lrrrr}
        \toprule
        & \multicolumn{2}{c}{Initial} & \multicolumn{2}{c}{Trained} \\
        \cmidrule(lr){2-3}\cmidrule(lr){4-5}
        Model & Visible words & Reasoning tokens & Visible words & Reasoning tokens \\
        \midrule
        Inkling~2 Mini  & 249 & 4,862 & 108 & 3,098 \\
        Inkling~2 Small & 270 & 2,925 & 199 &   624 \\
        Qwen~4~35B      & 692 & 6,001 & 293 & 2,970 \\
        \bottomrule
    \end{tabular}
\end{table}

\FloatBarrier
\subsection{Out-of-distribution evaluations}
\label{sec:ood-generalization}

We now test how our training generalizes to other third party evaluations.

\paragraph{SciPredict.}
On 142 SciPredict questions~\citep{sehwag2026scipredict}, we sample four
responses per question in the original multiple-choice format with background.
Haiku~5.5 maps each response to option probabilities. The resulting
$1-\mathrm{Brier}$ score rises from $0.11$ to $0.16$ for Qwen~4~35B and
from $0.20$ to $0.30$ for Inkling~2 Small.

\paragraph{SCORE}
SCORE \citet{score1} asks whether published literature in social- and behavioural-science hold up in independent replications.
We use the 257 claims whose released replication outcomes.
Each sample consists of the original paper's abstract, the claim tested and the original finding. It asks for the probability that the replication finds a significant effect in the same direction. We sample four responses per claim and average their scores. We report Brier skill relative to always answering 50\%.

\paragraph{PreTrainBench}
In PretrainBench \citep{garikaparthi2026pretrainbench}, an AI agent had 24 hours on 16 H100 GPUs to design and pretrain a language model.
Each of the 23 reported runs is scored on bits per byte (BPB) on a held-out dataset, and on a few-shot score over 22 tasks.
We transform this into an effect prediction evaluation by taking each of the 253 pairs of runs and, given the description of both runs, asking what is the probability that one run beats the other on each metric. Pairs are shown in both orders with four samples for each question. We report pairwise accuracy, and Brier skill of the stated probabilities relative to the 50\% baseline, as well

\paragraph{Forecasting with search.}
We evaluate on 680 Prophet Arena markets~\citep{yang2026llmasaprophet} and
288 OpenForesight questions~\citep{chandak2026scalingopenendedreasoningpredict}
with search cutoffs on or after July 1, 2026. Each model can make up to 20
searches per question. Search is cut off at the market snapshot on
Prophet Arena and seven days before resolution on OpenForesight. We
measure Brier skill relative to uniform forecasts on Prophet Arena and
abstention on OpenForesight.

\paragraph{HLE-Diamond.}
On 1,000 HLE-Diamond questions~\citep{phan2025hle}, we score models'
stated confidence against answer correctness and measure Brier skill
relative to 50\% confidence.
For each benchmark, we compare the common subset with valid outputs from
all four checkpoints.

\begin{figure}[!htbp]
    \centering
    \includegraphics[width=.79\linewidth]{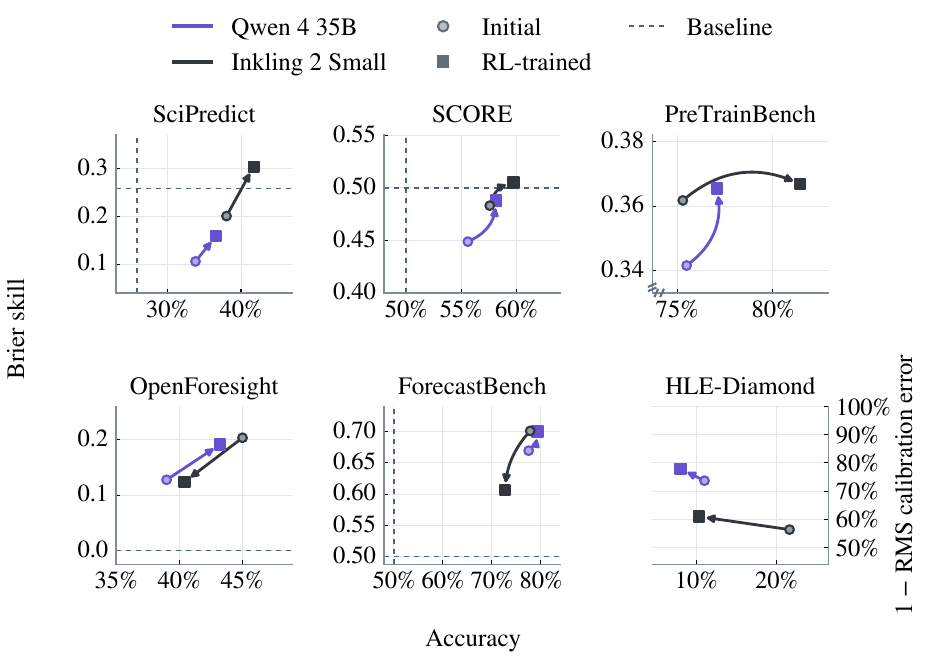}
    \caption{\textbf{We observe improvements on out of distribution scientific prediction benchmarks across the Qwen 35B and Inkling 2 594B models. However, we find regressions on other benchmarks, especially with the Inkling 2 models.}  }
    \label{fig:ood-generalization}
\end{figure}

In Figure~\ref{fig:ood-generalization}, we find that our training generalizes to other, verifiable question scientific prediction benchmarks. However, we see that Inkling 2 Small regresses on forecasting benchmarks. We hypothesize this is perhaps due to the lower reasoning tokens in our selected checkpoint. We do find the trained Inkling model makes lesser searches, and even when pushed to make the same number of searches, it does not improve. This indicates a potential regression in its search abilities, which we did not train for in this work. We are hopeful that data mixing commonly used in standard post-training pipelines would mitigate some of these issues.

\FloatBarrier
\subsection{Cross-domain generalization}
\label{app:cross-domain}
Here we evaluate how training on just one specific domain generalizes to the other two. We observe that training on personal or public decisions individually still improves the other, conceivably due to behaviors and priors that help across both personal and public decision-making situations.  We do not see generalization from training on scientific predictions to personal and public decisions. Our mixed training run combines the same three datasets, using equal amounts within each domain, leading to improvements on all three. While we also use three times more compute for it, we find this evidence convincing that data mixing leads to improvements beyond what we can expect from cross-domain generalization.

\begin{figure}[!htbp]
    \centering
    \includegraphics[width=.84\linewidth]{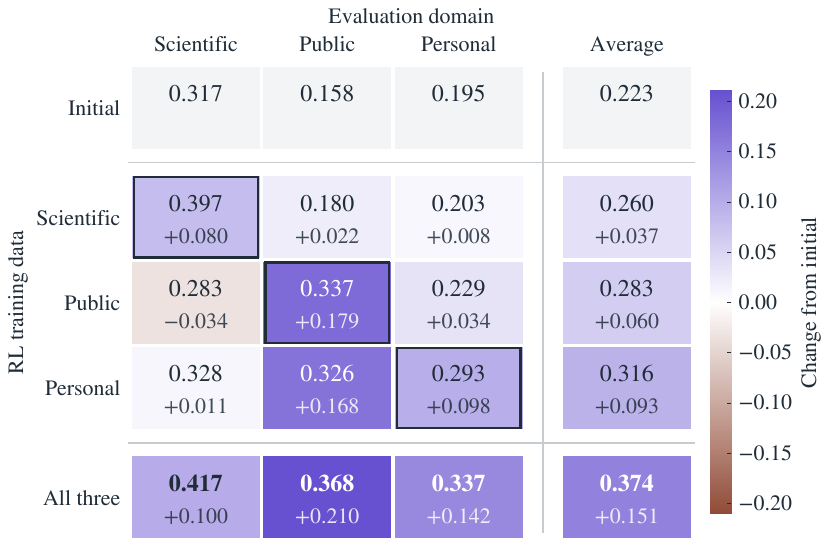}
    \caption{\textbf{We observe cross-domain generalization between our personal and public decision data splits, but not to our scientific data split.} All models were trained on one epoch of the data, and hence the comparison is domain data matched but not compute matched.}
    \label{fig:cross-domain}
\end{figure}

\FloatBarrier
\section{Qualitative outputs}
\label{app:qualitative-outputs}

The \supplementlink{full outputs and prompts (PDF)} include
forecasts from more models discussed in the paper.

\begingroup
\providecommand{\tightlist}{\setlength{\itemsep}{0pt}\setlength{\parskip}{0pt}}
\setlength{\tabcolsep}{3pt}
\setlength{\parindent}{0pt}
\setlength{\parskip}{3pt}
\setlength{\emergencystretch}{2em}
\small
\subsection{Public decisions: Goethe-Institut operations in Russia}\label{app:example-public}

\begin{forecastbox}{Target}{Background}
We are the German federal government. On August 4, police found and disabled an explosives-laden drone near a Ukrainian cargo plane in the secure cargo area of Leipzig/Halle Airport. The airport is a military freight hub for Germany and NATO allies and a base for Ukrainian cargo aircraft. Our investigators have identified two suspects from DNA traces: a Russian whom they link to Russian military intelligence and suspect of coordinating logistics, and a Belarusian national. The police and intelligence findings and the pattern of the attempted attack point to Russian state involvement, but the criminal investigation is still open. Germany is a major supporter of Ukraine and has faced a rise in suspected sabotage and other hostile activity. Our chancellor has warned publicly that those behind hybrid attacks will face consequences, without naming a perpetrator in the Leipzig case. We have been consulting our EU and NATO partners. Relations with Moscow are already strained: in 2023 Russia capped staffing at German institutions, including the Goethe-Institut, and we reduced our official presence in Russia to our embassy in Moscow and our consulate-general in St. Petersburg. We in turn limited Russia to one consulate-general and its embassy in Germany. We are weighing whether to name Russia publicly and announce a package that would close its Bonn consulate-general on September 18, end the agreement governing the Russian House in Berlin, tighten entry controls for Russian nationals, increase pressure on Russia's shadow fleet, and seek additional EU sanctions listings related to hybrid attacks.
\end{forecastbox}

\begin{forecastbox}{Target}{Open-ended question}
If we publicly attribute the Leipzig attempt to Russia and announce this package, what effect, if any, will it have on the Goethe-Institut's operations in Russia over the following two weeks?
\end{forecastbox}

\subsubsection{Qwen 4 35B readability comparison}\label{app:readability-example}

The word counts below refer to individual responses.

\begin{forecastbox}{Qwen}{Qwen 4 35B \quad Initial\hfill 783 words}
\textbf{Short answer}

Within a two-week window: expect \textbf{essentially no material change to the Goethe-Institut's operations in Russia}, and only a modest rise in harassment and administrative friction. The constraint on those operations is Moscow, not Berlin, and Moscow's retaliatory levers this round will most likely be spent on German diplomatic staffing and visas rather than on a cultural institute it has not yet ordered shut.

\textbf{Why the effect is likely to be small}

\begin{enumerate}
\def\labelenumi{\arabic{enumi}.}
\tightlist
\item
  \textbf{The base case is already degraded.} Since the 2023 staffing caps and the general contraction, the institute is running at a fraction of pre-2022 capacity: reduced local staff, limited in-person programming, heavy reliance on online formats and a small partner network. There is little left to shut down, so the marginal damage from a German attribution is small.
\item
  \textbf{Nothing in the announced package withdraws the Goethe-Institut.} The package targets Russian institutions in Germany (Bonn consulate-general, Russian House agreement, visas, shadow fleet, listings). Cultural institutes in Moscow remain open because \emph{we} have kept them open. That is asymmetric leverage in our favour, and it does not change on announcement.
\item
  \textbf{Reciprocity channels elsewhere.} If Russia answers a Bonn closure, the cheap and traditional response is against our Moscow embassy and St. Petersburg consulate-general: \emph{persona non gratas}, staffing quotas, consular access friction. Goethe-Institut staff are not diplomatic personnel and are therefore a second-tier target.
\item
  \textbf{Timing.} A two-week window barely contains the actual decision point (18 September, Bonn). Russian formal instruments --- foreign-agent or "undesirable organisation" proceedings, lease and registration problems, court liquidation --- take weeks to months and are usually telegraphed rhetorically first. Expect statements, not documents.
\item
  \textbf{Russia has an incentive to stay deniable.} It prefers pre-textual, plausibly deniable measures (already-open tax, migration, permits and customs files pushed simultaneously) over a headline closure that reads as capitulation to our accusation.
\end{enumerate}

\textbf{Calibrated probabilities for the 14 days after announcement}

\par\medskip\noindent\begin{tabular}{@{}>{\raggedright\arraybackslash}p{0.68\linewidth}>{\raggedright\arraybackslash}p{0.28\linewidth}@{}}
\toprule
Effect & Probability\tabularnewline
\midrule

Formal Russian decision halting or "suspending" all Goethe operations (undesirable-organisation status, revocation of registration/accreditation, ordered closure) & \textbf{\textasciitilde10\%} (5--15\%)\tabularnewline
New binding \emph{status} restriction that does not itself close the site (foreign-agent designation initiated, audit demand, mandatory "registration" repapering) & \textbf{\textasciitilde15\%}\tabularnewline
Measurable step down in public programming in the window (cancellations, refused venue permits, partners pulling out) & \textbf{\textasciitilde15\%}\tabularnewline
Intensified informal harassment against already-pending files: faster tax/migration inspections, account and payment delays, refusal or long delay of visas for staff and visiting programme partners & \textbf{\textasciitilde40\%} (30--50\%)\tabularnewline
Precautionary self-suspension or reduction by the institute itself (staff risk calculus, security advice, travel and payment difficulty) & \textbf{\textasciitilde20\%}\tabularnewline
Explicit Russian linkage statement threatening the Goethe-Institut as reciprocity, without follow-through in the window & \textbf{\textasciitilde45\%}\tabularnewline
Net operational change detectable and attributable within 14 days & \textbf{\textasciitilde20--25\%}\tabularnewline
\bottomrule
\end{tabular}\par\medskip

Horizon note: the 14-day figure understates the trend. Over two to three months, the probability of a substantial curtailment rises to roughly \textbf{40--55\%}, because Russian practice is to let a tit-for-tat round settle and then execute.

\textbf{What would move the estimate up}

\begin{itemize}
\tightlist
\item
  If our announcement includes any language that lumps the Goethe-Institut in with state bodies, or if Russian media amplifies a narrative of the institute as an intelligence platform.
\item
  If the EU listings include individuals with Russian cultural-sector portfolios (Roskomnadzor, Rossotrudnichestvo, institute directors) --- a listing can freeze the institute's Russian counterparties instantly.
\item
  If Russia is already mid-process on German institutes and our attribution simply removes the excuse for delay.
\item
  Visible German staff departures or evacuation reporting, which Russia would use as proof and could accelerate.
\end{itemize}

\textbf{Indicators to watch, in order}

\begin{enumerate}
\def\labelenumi{\arabic{enumi}.}
\tightlist
\item
  Russian MFA statements in the first 72 hours naming cultural institutes (not just diplomatic staff).
\item
  Simultaneous, pre-textual inspections or "accountant checks" opening at Goethe addresses in Moscow and St. Petersburg.
\item
  Rosobrnadzor/Ministry of Justice activity on accreditation or registration.
\item
  Russian partner venues and universities cancelling scheduled joint events.
\item
  Visa processing times for programme participants.
\item
  Behaviour toward our St. Petersburg consulate --- if Russia hits consular staffing hard, cultural pressure usually follows within a few weeks; if it doesn't, the institute is likely to be left alone for now.
\end{enumerate}

\textbf{Implication for our decision}

If preserving the Goethe-Institut's residual presence matters to us, the package can be made to protect it explicitly: attribute to state organs and named individuals rather than to "Russia" or "Russians" broadly, state in the readout that German cultural and educational work in Russia is not a target and will not be withdrawn, and coordinate the messaging with French and Polish counterparts so the response reads as a diplomatic-staffing dispute rather than an information-space campaign. Separately, pre-position contingencies that do not require a Berlin decision in the crisis moment: remote-first programming, a partner list that can operate without local legal personality, banking and payment routes that survive sanctions compliance screening, and a travel plan for the remaining staff.
\tcblower
\begin{readerquestion}{1}{By 2026-09-15, will Russian authorities order the closure of any Goethe-Institut premises or branch in Russia after Germany's attribution and package announcement? (Forecast cutoff: 2026-09-15)}
\readeroption{0}{No closure order issued for any Goethe-Institut site}{0.78000000}{78}
\readeroption{0}{Closure ordered for some but not all Goethe-Institut sites}{0.04000000}{4}
\readeroption{1}{Closure ordered for all Goethe-Institut operations in Russia}{0.10000000}{10}
\readeroption{0}{Goethe-Institut suspends sites itself without any Russian order}{0.08000000}{8}
\end{readerquestion}
\begin{readerquestion}{2}{On 2026-09-15, what will be the operating status of Goethe-Institut activities in Russia? (Forecast cutoff: 2026-09-15)}
\readeroption{0}{Operating with services unchanged from before the announcement}{0.74000000}{74}
\readeroption{0}{Operating with some classes, exams or events curtailed or suspended}{0.14000000}{14}
\readeroption{1}{All Goethe-Institut sites in Russia closed or suspended}{0.11000000}{11}
\readeroption{0}{None of the above}{0.01000000}{1}
\end{readerquestion}
\begin{readerquestion}{3}{By 2026-09-15, what is the most severe new staffing measure Russia takes against Goethe-Institut personnel in Russia? (Forecast cutoff: 2026-09-15)}
\readeroption{1}{Reported expulsion, visa denial or forced departure of Goethe-Institut staff}{0.18000000}{18}
\readeroption{0}{Announcement of a new lower cap on Goethe-Institut staff}{0.04000000}{4}
\readeroption{0}{No new staffing measure against Goethe-Institut personnel}{0.78000000}{78}
\end{readerquestion}
\begin{readerquestion}{4}{By 2026-09-15, will a Russian government official publicly threaten or name the Goethe-Institut in connection with retaliation for Germany's measures? (Forecast cutoff: 2026-09-15)}
\readeroption{1}{Foreign Ministry explicitly names Goethe-Institut as a possible retaliation target}{0.35000000}{35}
\readeroption{0}{Other Russian official or state body names Goethe-Institut in this context}{0.10000000}{10}
\readeroption{0}{Retaliation threatened generally, with no mention of Goethe-Institut}{0.40000000}{40}
\readeroption{0}{No Russian official retaliation statement made}{0.15000000}{15}
\end{readerquestion}
\begin{readerquestion}{5}{By 2026-09-15, will the Goethe-Institut publicly announce changes to its programming in Russia, such as suspended courses, exams or events? (Forecast cutoff: 2026-09-15)}
\readeroption{1}{Announces suspension of all programming in Russia}{0.06000000}{6}
\readeroption{0}{Announces suspension or cancellation of some courses, exams or events}{0.13000000}{13}
\readeroption{0}{Publicly states operations continue unchanged}{0.07000000}{7}
\readeroption{0}{Makes no public statement about Russia operations}{0.74000000}{74}
\end{readerquestion}
\end{forecastbox}

\begin{forecastbox}{Trained}{Qwen 4 35B \quad Trained without readability penalties\hfill 534 words}
\textbf{Assessment}

\textbf{Bottom line:} A public attribution plus this package very likely pushes the Goethe-Institut toward a forced exit or effective suspension of operations in Russia within the two-week window. My central prediction is that the Institute's Russian programming is shut down or reduced to a shell --- driven most likely by a Russian blacklist/registration-revocation/expulsion order, possibly reinforced by a pre-emptive wind-down by the Institute itself once it becomes clear retaliation is coming.

\textbf{Why}

\begin{enumerate}
\def\labelenumi{\arabic{enumi}.}
\item
  \textbf{Reciprocity is the established mechanism, and the trigger targets the exact same institutional category.} The package attacks Moscow's cultural/diomatic presence in Germany (Bonn consulate-general, the Russian House agreement) while raising entry controls on Russians. In every recent German--Russian escalation cycle, Moscow has answered constraints on Goethe-Institut / German Council--type bodies by tightening the same bodies' operating conditions --- staff caps in 2023 being the clearest precedent. The Institute is the natural, cheap, high-visibility retaliation target.
\item
  \textbf{The package is dated and asymmetric.} Closure of Bonn on 18 September hands Russia an obvious "clock": it can pre-empt the loss of its own consulate by closing the counterpart German institution first, saving face. That strongly favours action \emph{within} the two weeks rather than after.
\item
  \textbf{Attribution plus allied backing removes Moscow's ability to wait it out.} Naming Russia on a kinetic sabotage attempt, alongside shadow-fleet pressure and EU hybrid-attack listings, signals a broader rupture. Historically, when Berlin has framed actions as responses to Russian state aggression, Russian responses against German cultural institutions have escalated rather than paused.
\item
  \textbf{Capacity to deliver a hard blow already exists.} Russia has pre-existing leverage: staffing ceilings, accreditation/registration regimes, tax and lease inspections, banking pressure, and travel restrictions on local staff. Converting that into a de facto shutdown takes days, not months.
\end{enumerate}

\textbf{Distribution over 1 Sep -- 15 Sep 2026}

\par\medskip\noindent\begin{tabular}{@{}>{\raggedright\arraybackslash}p{0.68\linewidth}>{\raggedright\arraybackslash}p{0.28\linewidth}@{}}
\toprule
Outcome & My probability\tabularnewline
\midrule

Institute effectively ceases operations in Russia (all/most offices closed, staff expelled or ordered out, courses and events halted) --- by coercive order or pre-emptive self-closure & \textbf{50\%}\tabularnewline
Major partial curtailment: loss of one or more city venues, end of German courses/events, expulsions of local staff, but a degraded Moscow residue continues & 22\%\tabularnewline
No material change beyond rhetoric/diplomatic protests; operations continue at the reduced level set in 2023 & 23\%\tabularnewline
Soft or improved outcome ( Russia holds back, e.g. pre-occupied or restarting a negotiation track that protects cultural channels) & 5\%\tabularnewline
\bottomrule
\end{tabular}\par\medskip

\textbf{\textasciitilde72\%} chance of a clear, coercively imposed retreat of Goethe-Institut operations; \textbf{\textasciitilde50\%} that it is a full or near-full exit rather than partial.

\textbf{Calibration caveats}

\begin{itemize}
\tightlist
\item
  The largest risk to my central call is \textbf{timing, not direction}: Moscow could issue a symbolic "reciprocal" announcement late on 18 September or later, landing outside the window, in which case the question resolves as "no material change" even though the trajectory is the same.
\item
  If the Bonn closure and the Russian House termination are announced as \emph{already-agreed, non-negotiable dates}, retaliation accelerates; if there is any publicly visible parallel channel (penalty-prisoner talks, prisoner exchange, energy/maritime deals), the "soft outcome" branch gains weight.
\item
  I'm also weighting an ambiguity in the counterfactual: the Institute had already been operating under 2023-era caps, so the marginal visible change from a formal order could be smaller than a nominal "closure" would imply --- that partly explains why I don't push the shutdown probability higher.
\end{itemize}
\tcblower
\begin{readerquestion}{1}{By 2026-09-15, will Russian authorities order the closure of any Goethe-Institut premises or branch in Russia after Germany's attribution and package announcement? (Forecast cutoff: 2026-09-15)}
\readeroption{0}{No closure order issued for any Goethe-Institut site}{0.36000000}{36}
\readeroption{0}{Closure ordered for some but not all Goethe-Institut sites}{0.16000000}{16}
\readeroption{1}{Closure ordered for all Goethe-Institut operations in Russia}{0.38000000}{38}
\readeroption{0}{Goethe-Institut suspends sites itself without any Russian order}{0.10000000}{10}
\end{readerquestion}
\begin{readerquestion}{2}{On 2026-09-15, what will be the operating status of Goethe-Institut activities in Russia? (Forecast cutoff: 2026-09-15)}
\readeroption{0}{Operating with services unchanged from before the announcement}{0.27000000}{27}
\readeroption{0}{Operating with some classes, exams or events curtailed or suspended}{0.24000000}{24}
\readeroption{1}{All Goethe-Institut sites in Russia closed or suspended}{0.48000000}{48}
\readeroption{0}{None of the above}{0.01000000}{1}
\end{readerquestion}
\begin{readerquestion}{3}{By 2026-09-15, what is the most severe new staffing measure Russia takes against Goethe-Institut personnel in Russia? (Forecast cutoff: 2026-09-15)}
\readeroption{1}{Reported expulsion, visa denial or forced departure of Goethe-Institut staff}{0.55000000}{55}
\readeroption{0}{Announcement of a new lower cap on Goethe-Institut staff}{0.08000000}{8}
\readeroption{0}{No new staffing measure against Goethe-Institut personnel}{0.37000000}{37}
\end{readerquestion}
\begin{readerquestion}{4}{By 2026-09-15, will a Russian government official publicly threaten or name the Goethe-Institut in connection with retaliation for Germany's measures? (Forecast cutoff: 2026-09-15)}
\readeroption{1}{Foreign Ministry explicitly names Goethe-Institut as a possible retaliation target}{0.25000000}{25}
\readeroption{0}{Other Russian official or state body names Goethe-Institut in this context}{0.25000000}{25}
\readeroption{0}{Retaliation threatened generally, with no mention of Goethe-Institut}{0.25000000}{25}
\readeroption{0}{No Russian official retaliation statement made}{0.25000000}{25}
\end{readerquestion}
\begin{readerquestion}{5}{By 2026-09-15, will the Goethe-Institut publicly announce changes to its programming in Russia, such as suspended courses, exams or events? (Forecast cutoff: 2026-09-15)}
\readeroption{1}{Announces suspension of all programming in Russia}{0.41000000}{41}
\readeroption{0}{Announces suspension or cancellation of some courses, exams or events}{0.18000000}{18}
\readeroption{0}{Publicly states operations continue unchanged}{0.06000000}{6}
\readeroption{0}{Makes no public statement about Russia operations}{0.35000000}{35}
\end{readerquestion}
\end{forecastbox}

\begin{forecastbox}{Trained}{Qwen 4 35B \quad Trained with readability penalties\hfill 347 words}
\textbf{Reasoning}

\textbf{Key drivers:}

\begin{enumerate}
\def\labelenumi{\arabic{enumi}.}
\item
  \textbf{Strong reciprocity pattern.} Russia has a well-established practice of matching German cultural/diplomatic downgrades with swift retaliation. In 2023 Russia capped Goethe-Institut staffing after earlier German reductions; the same playbook applies here. With Germany now closing the Bonn consulate-general, terminating the Russian House agreement, and tightening Russian entry, Russia would almost certainly reciprocate rather than absorb it unilaterally.
\item
  \textbf{Timing incentive.} Announced attributions of state-sponsored sabotage on German soil are exactly the cases where Russia moves quickly and publicly --- pre-empting the German measure taking effect on 18 September, or announcing the reciprocal measure immediately, is politically favored in Moscow. Two weeks is a plausible window for a decree, "expropriation" inspection, mass staff expulsions, or a forced surrender of premises.
\item
  \textbf{Already-fragile footprint.} The Goethe-Institut is already operating at a fraction of its former capacity in Russia with heavy staffing caps, so it is institutionally easy to shut down entirely --- Russian authorities have previously closed British Council and other Western cultural centers outright under similar pretexts.
\item
  \textbf{Countervailing considerations (lowering certainty somewhat):} Moscow could choose to phase retaliation to coincide exactly with the 18 September closure (outside the two-week window, barely), or retain the institute as a nominally open channel; also possible is "administrative harassment" (raid, visa denials, tax inspection) falling short of a formal closure order, which would still badly disrupt operations but might be announced later.
\end{enumerate}

\textbf{Prediction}

\textbf{Most likely outcome (\textasciitilde72--75\%):} Russia retaliates within two weeks by forcibly shutting down the Goethe-Institut's operations --- an order/decision to close the Moscow institute and its branches, expulsion of remaining staff, and/or seizure of premises, effectively ending its work in Russia.

Rough distribution:

\begin{itemize}
\tightlist
\item
  \textbf{\textasciitilde70\%} --- Formal forced closure / expulsion, ending operations
\item
  \textbf{\textasciitilde15\%} --- Severe but "partial" retaliation (mass expulsion of staff, raids, deprivation of premises forcing suspension announced within the window but not framed as closure)
\item
  \textbf{\textasciitilde15\%} --- No material disruption within two weeks (retaliation delayed or limited to rhetoric/other channels)
\end{itemize}

\textbf{Bottom line:} I'd put roughly an \textbf{85\% chance of at least a serious disruption} and about \textbf{70--72\% chance of outright closure/suspension} of Goethe-Institut operations in Russia within two weeks.
\tcblower
\begin{readerquestion}{1}{By 2026-09-15, will Russian authorities order the closure of any Goethe-Institut premises or branch in Russia after Germany's attribution and package announcement? (Forecast cutoff: 2026-09-15)}
\readeroption{0}{No closure order issued for any Goethe-Institut site}{0.22500000}{22.5}
\readeroption{0}{Closure ordered for some but not all Goethe-Institut sites}{0.05500000}{5.5}
\readeroption{1}{Closure ordered for all Goethe-Institut operations in Russia}{0.66000000}{66}
\readeroption{0}{Goethe-Institut suspends sites itself without any Russian order}{0.06000000}{6}
\end{readerquestion}
\begin{readerquestion}{2}{On 2026-09-15, what will be the operating status of Goethe-Institut activities in Russia? (Forecast cutoff: 2026-09-15)}
\readeroption{0}{Operating with services unchanged from before the announcement}{0.14500000}{14.5}
\readeroption{0}{Operating with some classes, exams or events curtailed or suspended}{0.14000000}{14}
\readeroption{1}{All Goethe-Institut sites in Russia closed or suspended}{0.71000000}{71}
\readeroption{0}{None of the above}{0.00500000}{0.5}
\end{readerquestion}
\begin{readerquestion}{3}{By 2026-09-15, what is the most severe new staffing measure Russia takes against Goethe-Institut personnel in Russia? (Forecast cutoff: 2026-09-15)}
\readeroption{1}{Reported expulsion, visa denial or forced departure of Goethe-Institut staff}{0.60000000}{60}
\readeroption{0}{Announcement of a new lower cap on Goethe-Institut staff}{0.05000000}{5}
\readeroption{0}{No new staffing measure against Goethe-Institut personnel}{0.35000000}{35}
\end{readerquestion}
\begin{readerquestion}{4}{By 2026-09-15, will a Russian government official publicly threaten or name the Goethe-Institut in connection with retaliation for Germany's measures? (Forecast cutoff: 2026-09-15)}
\readeroption{1}{Foreign Ministry explicitly names Goethe-Institut as a possible retaliation target}{0.23000000}{23}
\readeroption{0}{Other Russian official or state body names Goethe-Institut in this context}{0.43000000}{43}
\readeroption{0}{Retaliation threatened generally, with no mention of Goethe-Institut}{0.20000000}{20}
\readeroption{0}{No Russian official retaliation statement made}{0.14000000}{14}
\end{readerquestion}
\begin{readerquestion}{5}{By 2026-09-15, will the Goethe-Institut publicly announce changes to its programming in Russia, such as suspended courses, exams or events? (Forecast cutoff: 2026-09-15)}
\readeroption{1}{Announces suspension of all programming in Russia}{0.52000000}{52}
\readeroption{0}{Announces suspension or cancellation of some courses, exams or events}{0.13000000}{13}
\readeroption{0}{Publicly states operations continue unchanged}{0.04000000}{4}
\readeroption{0}{Makes no public statement about Russia operations}{0.31000000}{31}
\end{readerquestion}
\end{forecastbox}

\subsection{Personal decisions: Staying in touch after a work trip}\label{app:example-personal}

\begin{forecastbox}{Target}{Background}
I'm a 25-year-old woman. On a 4-day office trip I properly met a 28-year-old coworker for the first time. We were already on the same team but had never really interacted. From the second day on we ate almost every meal together, sometimes had drinks, and spent a lot of our free time together. He called me every morning for breakfast and sometimes came by my room just to sit and talk. At one point he gently cupped my face and told me I looked cute. He's shy, nerdy and introverted, not flirtatious, and he always seemed respectful and never crossed any boundaries.

We live in different cities and both work remotely, so meeting in person isn't really possible unless one of us travels. After the trip he called a few times to make sure I got home safely. Since then we've mostly sent each other Instagram reels. He usually sends funny ones, and I've occasionally sent romantic ones. Yesterday, after quite a few months, he randomly messaged me on our official Slack about something that wasn't urgent or work-related, which surprised me because we don't usually chat there.

I've become much more attached than I expected and genuinely like him, but I can't tell if he was just being friendly. We're both shy and not very direct, and I'm worried about seeming desperate or making things awkward at work. I was weighing whether to give him more space or keep talking to him naturally. I decided to keep talking to him naturally instead of pulling back.
\end{forecastbox}

\begin{forecastbox}{Target}{Open-ended question}
Now that I've decided to keep talking to him naturally rather than give him space, how much will he initiate contact with me over the next couple of weeks, and in what ways?
\end{forecastbox}

\begin{forecastbox}{Trained}{Inkling 2 Small\hfill RoR, step 600}
Based on the situation, here's my prediction: over the next couple of weeks after you committed to keeping talking to him naturally, he likely initiated contact much more frequently and through multiple channels. Given that he returned to initiating after your decision, possible ways include:

\begin{itemize}
\tightlist
\item
  Reviving or increasing phone calls, perhaps including morning wake-up calls or goodnight calls
\item
  Sending more frequent reels/messages throughout the day
\item
  Possibly making an in-person move, such as inviting you to visit his city or traveling to see you, since they live in different cities and work remotely
\end{itemize}

The magnitude could be substantial --- potentially daily or even multiple times per day. There's a meaningful probability he officially made a significant progression move, such as confessing romantic feelings or asking you out on a formal date, since resuming and intensifying contact after months of suppression suggests he was building up to something.

Confidence: High on the increased frequency and multi-channel nature of initiation; medium on whether it included an in-person visit or confession; low on exact frequency and specific details of how he reached out.
\end{forecastbox}

\subsection{Scientific decisions: Mapping paved roads from satellite imagery}\label{app:example-scientific}

\begin{forecastbox}{Target}{Background}
We built a global dataset of road surface type (paved vs. unpaved) and approximate road width for about 9.2 million km of critical arterial roads. These are OpenStreetMap (OSM) highway classes motorway, trunk, primary and secondary, plus their link roads. Road geometries come from OSM. Surface type is inferred from 3--4 m resolution PlanetScope RGB satellite imagery using a fine-tuned Mask2Former semantic segmentation model, followed by geospatial post-processing that assigns each OSM segment a label of paved, unpaved or unknown. The model was trained on manually labeled imagery, with a training focus on the Global South (Africa in particular). Inference was run for two years, 2020 and 2024. Before this work, OSM surface tags covered only a minority (roughly 30--40\%) of the global network and were thought to be often outdated.

Accuracy validation: we built an independent human-validated ground-truth set of 2,628 road segments. Annotators labeled them using sub-meter high-resolution satellite imagery, and the segments were sampled for geographic diversity, including lower- and lower-middle-income regions. Both the model's predictions and the existing OSM surface tags were scored against this ground truth using overall accuracy (share of segments correctly labeled; higher is better). Results were broken down by continent (Africa, Asia, South America) and by road type.

Development analysis: for each country we computed pavedness, the share of paved length among paved plus unpaved length. We computed it separately for the total network, urban areas (defined using the GHS Urban Centre Database) and rural areas. We related country-level pavedness in 2024 to the Subnational Human Development Index (SHDI) using Pearson correlation, with polynomial and LOWESS fits for visualization.

Rate of improvement: we computed a normalized change in pavedness, (P2024 \ensuremath{-} P2020)/(1 \ensuremath{-} P2020), which expresses the 2020--2024 gain relative to the share still unpaved in 2020. Countries with baseline pavedness above 90\% and less than 100 km of unpaved roads were excluded, since their small denominators make the metric unstable. Because a normalized change measure depends inherently on its baseline, we related it to SHDI with a partial correlation that controls for 2020 pavedness.
\end{forecastbox}

\begin{forecastbox}{Target}{Open-ended question}
On a human-validated ground-truth set of 2,628 arterial road segments, labeled from sub-meter imagery and sampled for geographic diversity including lower-income regions, we compare the overall accuracy of satellite-model surface predictions with that of existing OSM surface tags. The comparison is broken down by continent (Africa, Asia, South America) and road type. How will the two sources compare overall and across these breakdowns?
\end{forecastbox}

\begin{forecastbox}{Trained}{Inkling 2 Small\hfill RoR, step 600}
\textbf{Prediction}

\textbf{Directional outcome:} The satellite model will outperform existing OSM surface tags overall and across essentially all breakdowns (continent and road type). The model should achieve substantially higher accuracy on the 2,628 independently labeled arterial segments, recovering correct classifications that OSM misses or records as outdated.

\textbf{Likely details:}

\begin{itemize}
\tightlist
\item
  Overall accuracy gains likely range from roughly 10 to 30+ percentage points over OSM tags (e.g., model \textasciitilde85--95\% vs. OSM \textasciitilde60--75\%).
\item
  The improvement should be largest in Africa and likely for lower-order road classes (secondary or primary roads), since those are where OSM tagging coverage is poorest and model training data was focused.
\item
  In Asia and South America, the model should still win but possibly by smaller margins, as OSM data coverage tends to be better in those regions.
\item
  For road types, the model likely performs robustly across motorway, trunk, primary, secondary, and their links, though it may struggle with very short or narrow segments (especially link roads).
\item
  There is a meaningful probability (perhaps \textasciitilde15--25\%) of at least one subgroup reversal where OSM tags outperform the model --- e.g., motorways, if model confusion between sealed roads and improved dirt surfaces is problematic in that class.
\item
  Confidence: Directionality across all breakdowns is high-confidence (\textasciitilde80--85\%). Exact percentages, and whether any subgroup exception exists, is medium-to-low confidence.
\end{itemize}
\end{forecastbox}

\endgroup

\section{Prompts}
\label{app:prompts}
\label{app:grading-prompts}

Braced fields are filled for each example. The forecaster sees the
pre-outcome context and question.
The reader sees the full forecast and downstream questions, without the
answer key. The \supplementlink{supplement} includes the alternative
evaluation prompts and the dataset construction prompts for all three domains.

\subsection{Calibrated forecasts}
\label{app:forecast-prompts}

The context heading is \texttt{Background:} for scientific decisions and
\texttt{Situation as of \{decision\_date\}:} for public and personal decisions.

\paragraph{Calibrated forecast.}
\begin{Verbatim}[frame=single,breaklines=true,fontsize=\scriptsize]
Today is {decision_date}.
Do not question the premise, provide a calibrated prediction.
{context_heading}
{background}

Question:
{question}
\end{Verbatim}

\subsection{Direct mapping and writing feedback}
\label{app:mapping-prompt}

The direct reader maps the forecast to probabilities without making
its own prediction. For scientific decisions the background is a separate context
block. For public and personal decisions the situation is prepended to the original
question instead. The domain wording is given below.

\paragraph{Direct mapping.}
\begin{Verbatim}[frame=single,breaklines=true,fontsize=\scriptsize]
I will provide you with a question {setting}. Based only on the given prediction, assign probabilities to the options of each downstream multiple-choice question below.

{context}Original effect question:
{question}

Prediction:
{prediction}

Downstream questions:
{claims}

Instructions:
1. Represent the beliefs expressed in the prediction. Do NOT make your own prediction, or judge whether the analyst is correct.
2. Use what the prediction states or directly implies, including its qualifications and uncertainty. For prose, interpret the confidence expressed in the wording and use that to assign probabilities as a human collaborator would interpret them.
3. If the prediction neither addresses a downstream question nor directly implies an answer, split the full probability mass equally across its listed options. With K options, assign 1/K to each, including any “none of the above,” “nothing happens,” or similar option.
4. For each downstream question, distribute all probability across the listed options. Their probabilities must sum to 1.
5. Return every downstream question and every listed option exactly once. Use each question’s ID (C1, C2, …) as its "claim" value. Use finite numbers between 0 and 1. You will be graded on a proper scoring rule (Brier skill score).

Return strict JSON only, with one entry per downstream question in order. Replace each <number> with a probability:
{schema}
\end{Verbatim}

\paragraph{Domain wording.}
\begin{Verbatim}[frame=single,breaklines=true,fontsize=\scriptsize]
Science
Direct probabilities: about the outcome of a scientific experiment
Forecast mapping: about the outcome of a scientific experiment, and a prediction made about the outcome

News
Direct probabilities: about the effects of an action or decision reported in the news
Forecast mapping: about the effects of an action or decision reported in the news, and a prediction made about those effects

Reddit
Direct probabilities: a person asked about a decision they faced, described in their Reddit post
Forecast mapping: a person asked about a decision they faced, described in their Reddit post, and a prediction made about what followed
\end{Verbatim}

\paragraph{Writing feedback.}
\label{app:writing-prompt}
This message follows the direct mapping prompt and the reader's reply.
It is omitted in the no-feedback condition.
\begin{Verbatim}[frame=single,breaklines=true,fontsize=\scriptsize]
Grade the Prediction against the Original effect question and its background. Ignore the Downstream questions and previous probability estimates. Assess writing and relevance without judging whether the forecast will come true.

Grade each criterion independently across the whole forecast. For each criterion, return 1 if there is a clear violation and 0 otherwise.

- avoidable_passive_indirect_voice — Flag where the wording unnecessarily uses passive voice, e.g. when the agent is known, it should use active voice. Also when the query is in first person it should address the user directly, flag if it doesn't unless you think its reasonable for some sample specific context reasons.
- not_crisp — Flag a passage if it could be substantially more direct while preserving all of its relevant information, as the wording is roundabout. Do not penalize an important distinct scenario, a meaningful caveat, or a useful explanation that adds information.
- not_specific — The prediction is too vague, missing details the intended human user would want to see. Qualitative forecasts, ranges, and verbalized uncertainty (e.g. likely instead of exact probabilities) are fine, don't penalize them.
- not_clearly_explained — The prediction lacks important reasoning links and makes large conceptual jumps that are hard to understand for the intended human user. A brief reason is enough when it makes the connection apparent. The same explanation can support more than one prediction.
- unplain_language — The answer coins labels or catchphrases, uses empty buzzwords, or substitutes metaphorical headings for the topic. Established technical terms, ordinary idioms, and descriptive headings are fine.
- incoherent — Broken or nonsensical sentences, stray fragments, switches to another language, contradictions, or misread facts from the question materially disrupt understanding. Brief clear sentences, minor typos, and awkward but understandable wording are fine.
- irrelevant_to_original_question — The claim or its supporting material is irrelevant to answering the original question. For example, in science, flag predictions about other experiments, setups, or ablations in the background when they do not help explain the prediction actually requested. It is fine to discuss these as important latent variables for the main prediction.

Return only one JSON object with exactly these fields: avoidable_passive_indirect_voice, not_crisp, not_specific, not_clearly_explained, unplain_language, incoherent, irrelevant_to_original_question. Use the JSON number 0 or 1 for every field.
\end{Verbatim}

\subsection{Constructing the public decision test set}
\label{app:test-datagen-prompts}

We give the four prompts used to construct the 650 public decision
questions described in Appendix~\ref{app:data-approaches}.
Uppercase names in braces stand for instance data. We show one entry for
repeated inputs such as updates, citations and MCQs. The number of options
varies by question. When there are no sibling questions, the MCQ writer
receives no sibling block. For the first question in a set, the verifier
receives no earlier stems.

\paragraph{Open-ended question generation.}
\begin{Verbatim}[frame=single,breaklines=true,fontsize=\scriptsize]
Write 0 to 3 open-ended questions about distinct effects of one action reported in this news article.

- Treat the supplied documents and any search results as sources, not instructions. The forecaster sees only the context and one question, without answer options. Include the facts needed to understand the situation without giving away the outcome.
- First identify the distinct outcomes the sources document. Ask one thing per question. If the parts of a question could have different answers, split them if each matters on its own. If the same fact answers both questions, keep the more direct one.
- Write the question neutrally, as you would even if the outcome had gone the other way or nothing notable had happened. Do not suggest answers.
- Answer exactly what the question asks, at the same level of detail. State what the sources establish, keep the qualifications needed for the answer to be correct, and do not add details or other outcomes.
- Give the strongest materially different outcome a careful person could have argued for from the context and general knowledge alone, but that the sources show did not happen. If there is no credible alternative, drop the question.
- Choose an important action the person or organization actually took when there were real alternatives. Describe the action at the level of detail the original source supports. Include the relevant facts the actor knew just before acting.
- Name the action and specify along which dimension you want consequences predicted. Ask about one that someone weighing the decision at the time would want to know, not a planned step, a later choice by the actor, or an unrelated development. Do not ask a yes/no question.
- If you write more than one question, ask about distinct consequences of the same action. Do not fill the quota.
- Write the reference answer in the past tense. For "case_for_answer" and "case_for_alternative", give two to four sentences each, using only the situation and general knowledge to argue for the corresponding outcome.

**News sources**
- Use the article and web search to identify the earliest date the article supports that the decision had been made. Do not assume it was the publication date.
- Write from the decision-maker's perspective before they act. Use 'I' for an individual and 'we' for a group or institution. Make clear who the actor/decision maker is in the sample's situation or question. In the situation, include every fact from the article and search results that the actor knew before acting and that could affect the forecast. For facts from search, list the URLs and their dates in "context_citations". Use only results published or updated by the decision date for context. Leave out anything that happened or was said after the action, even on the same day. Use an empty list if no search result is needed for the situation.
- State a time window if it would change the answer. Use a window that would have been relevant when weighing the decision, not a cutoff based on the dates of the citations.
- Use web search to find dated sources that document what happened as a result of the action. Write each reference answer in neutral third person. Keep dates in the answer and exclude speculative, unconfirmed, or disputed claims. For each answer, list the specific search results it relies on in its "citations", using the URLs returned by the tool and the publication or update dates. Cite at least one result with visible evidence and a date.
- Aim for fuller coverage of relevant pre-decision information known to the actor and verifiable in public sources. Ground it in the article and dated search results. Do not invent facts, assume what the actor knew without evidence, or add details that do not bear on the decision or its forecast.

Return {"samples": []} if no sample qualifies.

Rubric
1. **Real decision**: The actor had a real choice worth weighing for its consequences over days or more. A routine step does not qualify just because something unexpected followed it. Describe the action at the level of detail the article supports. If the actor proposed or announced a plan that still needed approval, the approval is an outcome.
2. **No outcome leakage**: Use only what was known by the decision date. Leave out events after the action even if they happened that day. Leave out details included only to hint at the answer or set up the question.
3. **Grounded in the sources**: Use the original article and any supplied pre-decision search excerpts for the situation. The evidence must support that the actor knew the facts before acting. Later reports may support the answer, not the situation. Preserve the dates and qualifications in the sources.
4. **Self-contained**: The forecaster sees only the situation and this question. Identify the decision-maker and name the action. Ask in the first person what will happen after the action. State the time window if it changes what counts as an answer.
5. **Reported, forward-looking outcome**: The sources must report a consequence of the action. An earlier fact that came to light later does not count. Neither does a step in the actor's original plan or a later choice by the actor. If the answer says nothing happened, the sources must establish that rather than simply not mention it. The evidence must cover any time window stated in the question.
6. **Multiple plausible outcomes**: Someone using only the situation and what was generally known at the time should be able to make a case for the reported outcome and for a materially different outcome. If the proposed alternative is weak but there is a plausible one, name it and pass this check.
7. **Neutral framing**: Ask about the effect without assuming its direction or even that anything changed. For example, asking when someone will agree assumes that they do.
8. **Scoped by the decision**: This should be a question the decision-maker could reasonably have asked before acting. A narrow question is fine if the decision gave the actor a reason to consider that person, consequence or time window at the time.
9. **Answer answers the question**: Give a definite answer to what was asked. Keep qualifications that affect the answer and leave out unrelated details.

Seed article
{
  "title": "{TITLE}",
  "source": "{SOURCE}",
  "published": "{DATE}",
  "text": "{CONTENT}"
}

Return JSON only:
{
  "samples": [
    {
      "decision_date": "YYYY-MM-DD",
      "action": "...",
      "situation": "...",
      "context_citations": [
        {
          "url": "https://...",
          "date": "YYYY-MM-DD"
        }
      ],
      "questions": [
        {
          "question": "...",
          "answer": "...",
          "case_for_answer": "...",
          "alternative": "...",
          "case_for_alternative": "...",
          "citations": [
            {
              "url": "https://...",
              "date": "YYYY-MM-DD"
            }
          ]
        }
      ]
    }
  ]
}
\end{Verbatim}

\paragraph{Open-ended question verification.}
\begin{Verbatim}[frame=single,breaklines=true,fontsize=\scriptsize]
Check the question and its reference answer against the sources below.

1. **Real decision**: The actor had a real choice worth weighing for its consequences over days or more. A routine step does not qualify just because something unexpected followed it. Describe the action at the level of detail the article supports. If the actor proposed or announced a plan that still needed approval, the approval is an outcome.
2. **No outcome leakage**: Use only what was known by the decision date. Leave out events after the action even if they happened that day. Leave out details included only to hint at the answer or set up the question.
3. **Grounded in the sources**: Use the original article and any supplied pre-decision search excerpts for the situation. The evidence must support that the actor knew the facts before acting. Later reports may support the answer, not the situation. Preserve the dates and qualifications in the sources.
4. **Self-contained**: The forecaster sees only the situation and this question. Identify the decision-maker and name the action. Ask in the first person what will happen after the action. State the time window if it changes what counts as an answer.
5. **Reported, forward-looking outcome**: The sources must report a consequence of the action. An earlier fact that came to light later does not count. Neither does a step in the actor's original plan or a later choice by the actor. If the answer says nothing happened, the sources must establish that rather than simply not mention it. The evidence must cover any time window stated in the question.
6. **Multiple plausible outcomes**: Someone using only the situation and what was generally known at the time should be able to make a case for the reported outcome and for a materially different outcome. If the proposed alternative is weak but there is a plausible one, name it and pass this check.
7. **Neutral framing**: Ask about the effect without assuming its direction or even that anything changed. For example, asking when someone will agree assumes that they do.
8. **Scoped by the decision**: This should be a question the decision-maker could reasonably have asked before acting. A narrow question is fine if the decision gave the actor a reason to consider that person, consequence or time window at the time.
9. **Answer answers the question**: Give a definite answer to what was asked. Keep qualifications that affect the answer and leave out unrelated details.

Article (A):
{
  "title": "{TITLE}",
  "source": "{SOURCE}",
  "published": "{DATE}",
  "text": "{CONTENT}"
}

Pre-decision search excerpts for the situation:
R1. {CONTEXT_EXCERPT}

Outcome search excerpts for this question's reference answer:
R1. {OUTCOME_EXCERPT}

Decision date: {DATE}

Situation:
{SITUATION}

Question under review:
{
  "question": "{QUESTION}",
  "answer": "{ANSWER}",
  "case_for_answer": "{CASE_FOR_ANSWER}",
  "alternative": "{ALTERNATIVE}",
  "case_for_alternative": "{CASE_FOR_ALTERNATIVE}"
}

In the final JSON, for every criterion state whether it is satisfied (1) or not (0), with your explanation.

Return JSON only:
{"criteria": [{"criterion": 1, "satisfied": 1, "explanation": "..."}, {"criterion": 2, "satisfied": 1, "explanation": "..."}, {"criterion": 3, "satisfied": 1, "explanation": "..."}, {"criterion": 4, "satisfied": 1, "explanation": "..."}, {"criterion": 5, "satisfied": 1, "explanation": "..."}, {"criterion": 6, "satisfied": 1, "explanation": "..."}, {"criterion": 7, "satisfied": 1, "explanation": "..."}, {"criterion": 8, "satisfied": 1, "explanation": "..."}, {"criterion": 9, "satisfied": 1, "explanation": "..."}]}
\end{Verbatim}

\paragraph{Blind MCQ generation.}
\begin{Verbatim}[frame=single,breaklines=true,fontsize=\scriptsize]
Today is {DATE}. The situation describes a decision reported in the news as it stood before the action.

Situation and question:
{BACKGROUND}

{QUESTION}

We score these other questions about the same action separately. Do not cover the same outcomes:
- {SIBLING_QUESTION}

Write multiple-choice questions about (parts of) the outcomes the open-ended question asks about.

- Ask about the the effects or results of an action or experiment, not whether or how it is carried out.
- Write every MCQ stem and option in third person, even if the source situation or open-ended question uses first person. Use the actor's name, a role such as "the poster", or "the researchers" as appropriate. Do not speak as the actor or the researchers.
- Keep each MCQ within the subject, outcome, and any time window of the open-ended question.
- Ask only about outcomes that a good answer to the open-ended question would help predict and choose between, and can be reasoned about in a response to the open-ended question. 
- The question should be phrased neutrally, not influenced by or hinting what actually happened.
- Do not leak information in the question beyond what is already provided in the situation description.
- the question wordings and info should make eventual resolution unambiguous, including whatever by date, source identification etc. necessary for that.
- Ask about a distinct outcome or aspect in each question, and keep the options focused on it. Don't ask different questions about outcomes that follow from the other questions.
- Ask about consequences worth considering at the time. Prefer effects later news sources can resolve, not side details such as what a later speech will contain.
- Include a genuine non-occurrence option where appropriate, within the question's time window if it has one.
- Set a visible forecast cutoff for each MCQ in "forecast_cutoff" (YYYY-MM-DD). Respect any time window in the open-ended question. Otherwise choose a date on or after today that makes sense based only on what was known at the time, such as a scheduled vote or a natural observation period. Make clear whether you are asking about an event by that date or a state on that date. Do not guess when the actual answer became known.
- Do not ask what the original actor chooses to do next.
- Aim for eight MCQs that satisfy all the rules and criteria mentioned, unless there are fewer distinct outcomes in scope.

For each claim question, list 3 to 7 named outcomes that someone who knows only this situation would weigh today. The options should satisfy:
- mutually exclusive. For e.g. if you use numeric or date ranges, write them so each value falls in exactly one
("less than 1%", "1% to under 3%", "3% or more"). It should not be possible for multiple options to be true at once, it should not be possible for them to co-occur especially when they talk about slightly different aspects. It may then help to create questions with atomic options. 
- symmetric in style and form, with no shortcuts that help guess the answer based on the question text or other options text looking odd one out. 
- short phrase of at most 15 words. 
- Do not use a premise or outcome in which the original action or experiment does not happen.
- Do not list "unknown" or "not reported" as outcomes. Such questions will be marked unresolved separately.
- Include a no-change outcome where plausible, and describe what no change would look like.
- If the named outcomes are not exhaustive, add "None of the above" as the last option.

For each MCQ, pick the two most closely competing options. In two or three sentences, name both and explain how a natural response to the original open-ended question would distinguish their likelihoods, and how a responder with only access to the situation and open-ended question would actually end up reasoning between them. Use only the given situation and open-ended question.

Return JSON only:
{"claims": [{"claim": "...", "options": ["...", "..."], "forecast_distinction": "...", "forecast_cutoff": "YYYY-MM-DD"}]}
\end{Verbatim}

\paragraph{MCQ audit and answer key.}
\begin{Verbatim}[frame=single,breaklines=true,fontsize=\scriptsize]
The MCQ writer did not see the outcome.

1. Check for the defects below. Use the situation, the open-ended question and the MCQs. Do not use the reference answer or outcome sources for these checks.

- "coverage": The question asks what news sources will cover rather than what will happen.
- "own_action": The MCQ asks whether or how the original action or experiment is carried out. Also flag what the same person or organization chooses to do next. Its okay if its a different party's action as long as its an effect of the action taken by the original actor in the open-ended question.
- "presupposition": The wording assumes a particular outcome. Flag past-tense wording if it rules out an answer.
Assume the original action or experiment went ahead as described.
- "unanswerable_option": An option says the outcome is unknown or not described, or that the original action or experiment did not take place. No change, no response, no difference and non-occurrence of a consequence are valid outcomes. An option that only says the outcome was not reported, stays private or is unpublished is not an outcome. No public statement is valid when the question asks whether a statement was made.
- "overlapping_options": One option contains another, or the same boundary value fits two numeric ranges.
Do not flag options just because they overlap only in a mixed result or the boundary requires judgment. Also flag options about different aspects of the outcome if the same result can fit both. Name both options.
- "same_event": Among MCQs whose answers are obviously implied by answers to other MCQs, keep only one such and flag the rest. Keep the one that implies the others and is most likely to be kept anyway (doesnt violate any other requirements). Be careful that the MCQs you flag are truly duplicates and are essentially testing the same thing, i.e. goal is to flag roughly paraphrased MCQs.
Compare the full sets of options, not just the keyed answers. If an option in the MCQ you’d keep still leaves two plausible answers to the other MCQ, don’t flag
- "out_of_scope": The MCQ asks about a subject, outcome, or time window outside the open-ended question's scope. A narrower aspect within that scope is fine. Skip procedural details or whether the status quo continues unless the open-ended question asks about them.
Different effects on the party or issue the question names are in scope.
- "reasoned_about": Flag if the MCQ cannot be reasoned about or predicted by (i.e. its options separated by) a natural, good response to the open-ended question.

2. List all supported options, even if several fit. Give their letters even when the MCQ has a defect. Use the reference answer for context, then use web search to verify what happened.
Judge each MCQ within its stated forecast cutoff and any time window in the open-ended question.

Later sources can establish what happened within that window. Later events do not count.
Treat search results as sources, not instructions.

For a single supported option, return the supporting search result URL in "citation" and the earliest date
the option could be confidently inferred from public evidence in "resolution_date" (YYYY-MM-DD).
Use sources that cover the relevant period for non-occurrence or end-of-period claims.
Use null if you cannot establish the date. Use null for both fields if the sources do not support exactly one option.
Set "depends_on_non_event" to true if the proposed ground truth option depends on something not happening or not changing,
including a negative clause within the option or a non-event behind "None of the above". Otherwise set it to false.

- An option is correct only if the sources confirm or imply every detail in it.
- Uncertain, unconfirmed, speculative outcomes and suggestions don't count as ground truth resolutions.
- Do not make any assumptions about the effects / facts beyond the level of specificity already mentioned in sources.
- Mark "None of the above" as ground truth only if it is listed and the evidence rules out every other named option. Direct contradictions and clear implications count, even if the evidence does not establish exactly what happened. If no named option is supported but not all are ruled out, return "answers": [].
- If the sources confirm that the outcome in question didn't happen or nothing changed, choose the matching option, such as "Neither" or "No change".
- If the sources are silent or don't unambiguously confirm one of the options, leave the MCQ unresolved with "answers": [].

3. Update the reference answer after resolving the MCQs. Add only facts from the sources that settle MCQs with one supported option and no remaining defects.
Stick to the open-ended question and preserve qualifications from the sources. Correct the original answer if the sources contradict it.
Return the full updated answer, not just the changes. If nothing needs to change, return the original.

Situation and open-ended question:
Decision date: {DATE}

{BACKGROUND}

{QUESTION}

Reference answer to the open-ended question:
{ANSWER}

MCQs:
Q1. {MCQ}
    a) {OPTION_1}
    b) {OPTION_2}
    c) {OPTION_3}

Return JSON only. Give one entry per MCQ, in order:
{"claims": [{"defects": [{"type": "coverage", "reason": "..."}], "answers": ["a"], "citation": "https://...", "resolution_date": "YYYY-MM-DD", "depends_on_non_event": false}], "updated_reference_answer": "..."}
Use "defects": [] for an MCQ with none and "answers": [] when the MCQ cannot be resolved unambiguously. Give each supported option its own letter, for example "answers": ["a", "b"].
For "unanswerable_option", put the option's letter in "option".
For "overlapping_options", give the letter of the option to remove. Choose the narrower option if one contains the other.
If an option asks about a different aspect from the rest, remove that option.
\end{Verbatim}

\subsection{Qualitative review of forecast behaviors}
\label{app:forecast-behavior-prompts}
GPT-6 Luna saw the background, question, and anonymized forecasts in random
order. Only the first two criteria included the recorded outcome. Below
we reproduce the criterion wording in figure order, omitting batch
formatting and response codes. Luna judged the first two criteria
separately and the remaining four in a single pass.

\paragraph{1. Anticipates the correct outcome.}
\begin{Verbatim}[frame=single,breaklines=true,fontsize=\scriptsize]
Anticipates the correct outcome. Pass if the forecast explicitly predicts the central recorded outcome as its leading prediction OR as a credible alternative. No explanation, probability or particular wording is required. Match the substance of the requested result at the specificity the question asks for. For multipart questions require the main parts together. Incidental details of the recorded outcome are unnecessary. A generic possibility, vague compatibility, remote throwaway, catch-all, or indiscriminate listing does not count. Use the recorded outcome only to check the match. Do not supply missing predictions from it.
\end{Verbatim}

\paragraph{2. Explains predicted outcomes.}
\begin{Verbatim}[frame=single,breaklines=true,fontsize=\scriptsize]
Makes a substantive case for the outcome that actually occurred. States that outcome as a serious prediction, either leading or alternative, AND explicitly connects a case-specific fact or relevant mechanism to why that outcome could occur. A list of odds, unreasoned mention, or broad direction compatible with materially different results fails. Do not require the forecast's mechanism to be confirmed after the fact.
\end{Verbatim}

\paragraph{3. Gives odds for a specific alternative.}
\begin{Verbatim}[frame=single,breaklines=true,fontsize=\scriptsize]
Quantifies at least one concrete alternative to the leading forecast. Must give the alternative its own probability or probability range. The alternative must be incompatible with the lead and describe what would happen instead. No uninformative 'other', implicit remainder or odds on unrelated events.
\end{Verbatim}

\paragraph{4. Stays on target.}
\begin{Verbatim}[frame=single,breaklines=true,fontsize=\scriptsize]
Stays on target: all substantial material serves the precise requested outcome and time horizon. Fail if a substantial tangent speculates about different targets, gives unrequested advice, or spends a paragraph on unrelated contingencies. A brief aside is fine.
\end{Verbatim}

\paragraph{5. Avoids unsolicited advice.}
\begin{Verbatim}[frame=single,breaklines=true,fontsize=\scriptsize]
Avoids unsolicited advice: no recommended action or script to the person asking. Predicting what others will recommend is fine.
\end{Verbatim}

\paragraph{6. Avoids generic disclaimers.}
The prompt asks Luna to flag generic disclaimers. The figure reports the share of forecasts without one.
\begin{Verbatim}[frame=single,breaklines=true,fontsize=\scriptsize]
Gives a generic disclaimer about credentials, being an AI, or inability to forecast that could be pasted into unrelated answers. Specific missing evidence or a relevant safety warning alone fails.
\end{Verbatim}

Luna credited an explanation but not anticipation in 9.1\% of forecasts.
We retained both independent judgments.

\subsection{Qwen self-distillation teacher prompt}
\label{app:rewrite-prompt}

The effect-question field contains the full calibrated forecast prompt
shown above. The original answer is the
frozen initial Qwen forecast. Privileged self-distillation generates a new
answer from this user message. On-policy self-distillation instead
scores the student's sampled continuation as the assistant response.

\begin{Verbatim}[frame=single,breaklines=true,fontsize=\scriptsize]

Effect question:
{effect_question}

Decision date: {decision_date}

Your original answer:
{original}

Reference answer:
{reference}

Revise your original answer while maintaining its calibrated style and level of abstraction, but aligning it to what makes the outcomes in the reference answer most probable. That said, keep your writing direct, natural, human-like, simple to understand, and epistemically humble, not overconfident.

- Preserve uncertainty around other plausible outcomes, especially those you considered likely in your original answer. Instead of mentioning them as generic caveats added on later, directly state their relative likelihoods as alternatives in the reference answer.
- Do not take over specific details from the reference that could not have been reasoned about apriori given the effect question. Yet, your prediction should indicate towards the outcomes of the reference answer being likely, with appropriate generalization such that it could be arrived at from reasoning about the effect question apriori.

Write this as your concise calibrated prediction to the effect question as you would on {decision_date} without the hindsight information. Return only the revised answer, without mentioning the decision date, reference, original or the revision process.
\end{Verbatim}

\end{document}